\documentclass[preprint,12pt]{elsarticle}

\usepackage[utf8]{inputenc}
\usepackage[T1]{fontenc}
\usepackage{lmodern}
\usepackage{amsmath,amssymb}
\usepackage{graphicx}
\usepackage{booktabs}
\usepackage{array}
\usepackage{pdflscape}
\usepackage{afterpage}
\usepackage{threeparttable}
\usepackage{longtable}
\usepackage[dvipsnames]{xcolor}
\usepackage{microtype}
\usepackage[hidelinks]{hyperref}

\newcommand{\tb}{\tau_b}
\newcommand{\taubar}{\bar{\tau}_b}

\journal{Photoacoustics}

\begin{document}

\begin{frontmatter}

\title{Multimodal large language models can match human raters when comparing the quality of photoacoustic images}

\author[a]{Janek Gr\"ohl\corref{cor}}
\author[b]{Bruna Cotrufo}
\author[a]{Rakshana Murugan}
\author[c]{Francis Kalloor Joseph}
\author[b]{Kristen Meiburger}

\cortext[cor]{Corresponding author: \url{jgroehl@ukaachen.de}}
\affiliation[a]{organization={Institute for Experimental Molecular Imaging, University Hospital RWTH Aachen, Germany}}
\affiliation[b]{organization={InVisioning* Lab, PolitoBIOMed Lab, Department of Electronics and Telecommunications, Politecnico di Torino, Italy}}
\affiliation[c]{organization={Erasmus MC, Cardiovascular Institute, Department of Cardiology, Biomedical Engineering, Rotterdam, The Netherlands}}

\begin{abstract}
Multimodal large language models (MLLMs) increasingly read medical images, but photoacoustic (PA) images are rare in training data. We benchmarked eleven MLLMs on 436 human-labelled images from nine PA datasets, rating single images and comparing two versions of an object (two-alternative forced choice, 2AFC). The models named PA as the modality in only 6\% of answers, mostly taking it for ultrasound, MRI or CT. Rating single images, open models agreed weakly with human rankings (Kendall $\tau_b$ = 0.13--0.26) and proprietary models moderately (0.33--0.51), below the within-object agreement between raters (0.67). In 2AFC, some proprietary models reached human level (0.59--0.75). Agreement was highest for image-domain degradations and lowest for reconstruction methods, for models and raters alike. Fine-tuning two small open models raised agreement on their training datasets (median 0.15 to 0.95), but not on unseen ones. MLLMs compare PA image quality like humans but cannot yet rate single images reliably.
\end{abstract}


\begin{keyword}
Optoacoustic imaging \sep Image quality assessment \sep Foundation models \sep Fine-tuning
\end{keyword}

\end{frontmatter}

\section{Introduction}
\label{sec:intro}

Photoacoustic (PA) imaging (PAI) forms images of the optical absorption coefficient from the ultrasound waves emitted after excitation with pulsed light~\citep{beard2011biomedical,
wang2012photoacoustic}. The appearance of a PA image depends strongly on the hardware and acquisition: sparse or limited-view sampling, frame averaging, the assumed speed of sound, and the reconstruction algorithm all produce characteristic artefacts~\cite{rietberg2025artifacts}. Judging PA image quality therefore needs knowledge of how the image was formed, and expert quality labels are expensive~\citep{breger2026photiqa, francis2026photoacoustic, grohl2025digital}.\\

General-purpose multimodal large language models (MLLMs) answer free-text questions about images and are increasingly proposed as generalist readers of medical images~\citep{moor2023foundation}, including medical variants such as MedGemma~\citep{sellergren2025medgemma}. On natural photographs, MLLMs rate image quality with moderate agreement with human opinion~\citep{wu2024qbench}, and much better after training to output discrete quality levels~\citep{wu2024qalign}. {Zhu et al.\ instead prompted MLLMs to choose the better of two images (two-alternative forced choice, 2AFC) and aggregated the choices into a score per image by maximum a posteriori estimation. They found that models discriminated coarse quality differences well~\citep{zhu2024twoafc} and that training a model to compare improved single-image quality prediction~\citep{zhu2024compare2score}. For medical images, MedQ-Bench found that MLLMs assess quality across five modalities well below human experts, and that medical-specialised models did no better than general ones~\citep{liu2025medqbench}. PAI was not among these modalities, and datasets with human quality labels for PAI have only recently become available, from expert ratings~\citep{breger2026photiqa} and a large crowd-sourced comparison study~\citep{francis2026photoacoustic}.}
In PAI, MLLMs could support data curation, the assessment of new reconstruction methods, and quality control at the scanner, as recently shown with a support vector machine~\cite{lopez2026real}.
{Alongside single-image rating, we adopt the 2AFC paradigm for PA images, in what is, to our knowledge, the first benchmark of MLLMs for PA image quality, using a Bradley--Terry fit as the aggregation, and go beyond these works in three respects: we test whether the models recognise the imaging modality, compare them with a human level computed from the individual raters, and relate their agreement to where in the imaging chain two variants differ, from degradations of the formed image to the reconstruction method.}  At the scanner, there is usually no reference or second image, so such a tool must judge a single image on an absolute scale. PA images are, however, rare in MLLM training data, and it is unknown whether MLLMs recognise the modality, whether their quality judgements agree with human raters, and whether any shortfall lies in what the model sees, in what it can express, or in the missing comparison.\\

\begin{figure}[h!tb]
    \centering
    \includegraphics[width=1.0\linewidth]{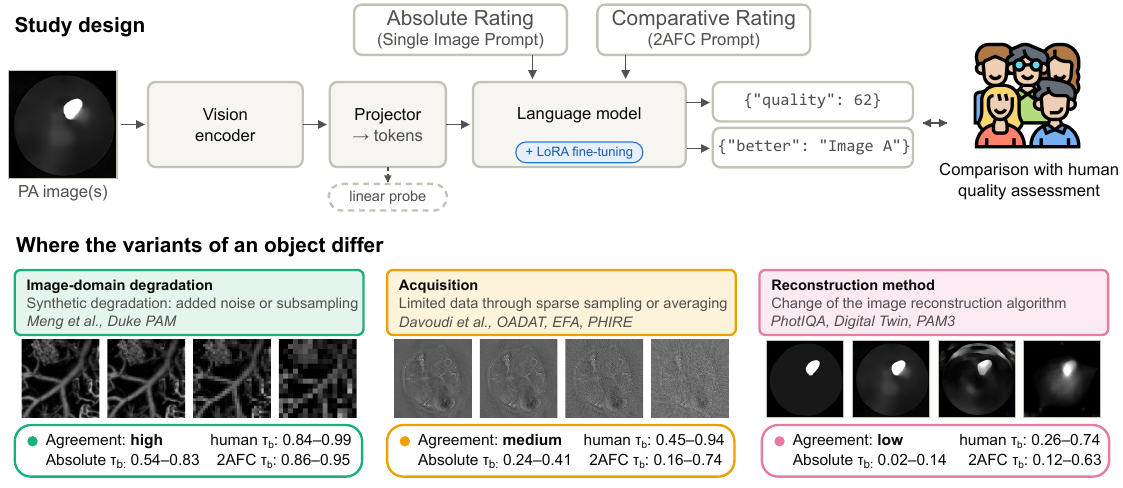}
    \caption{\textbf{Study overview. Top:} Eleven MLLMs rate single PA images (absolute rating, with a na\"ive (v1) or targeted (v2) prompt) and choose the better of two variants of one object (comparative rating, 2AFC). Their answers are compared with human quality labels. A linear probe and LoRA fine-tuning test the visual features and supervised adaptation. \textbf{Bottom:} The three dataset tiers with example variants of one object. Agreement is the within-object Kendall $\tau_b$, given as the range over the tier's datasets of the median over the eleven models (absolute with v2, and 2AFC) and of the human level (one rater against the others). Figure created using resources from \url{Flaticon.com}.}
    \label{fig:overview}
\end{figure}

{We distinguish absolute rating, in which a model scores a single image on a fixed scale without a reference, from comparative rating, in which it chooses the better of two versions of the same object.} We answer five questions on a benchmark of nine PA datasets, four of which we labelled for this study (Fig.~\ref{fig:overview}):
\begin{enumerate}
  \item \textbf{Recognition:} Do MLLMs identify an unlabelled PA image as PAI?
  \item \textbf{Absolute quality:} Do MLLM ratings of single images agree with human labels, how do they compare with established image quality measures, and does this depend on the prompt, model size, and kind of degradation?
  \item \textbf{Comparative quality:} Do MLLMs agree with humans when choosing the better of two versions of an object, the task the human raters performed?
  \item \textbf{Representation:} Can human quality be read from the models' visual features?
  \item \textbf{Adaptation:} Does fine-tuning on human labels improve agreement, and does it transfer to unseen datasets?
\end{enumerate}

\section{Methods}
\label{sec:methods}

All experiments used the same fixed subsets of nine openly available PA datasets (Table~\ref{tab:datasets}) and eleven MLLMs. The models were tasked with zero-shot rating of single images and pairs of images and were compared with established image quality measures. We further fine-tuned two 4-billion-parameter models to assess the effect of supervised fine-tuning on the quality rankings. Further details are given in \ref{app:methods}.

\subsection{Datasets}
\label{sec:datasets}

All datasets were converted to a common format with the open-source IPASC image quality assessment framework \texttt{ipasc\_iqa} (\url{https://github.com/IPASC/ipasc-iqa}). Each dataset consists of \emph{objects} (a scene, phantom or patch), each in several versions (\emph{variants}) and with one reference image (Table~\ref{tab:datasets}). For seven datasets, the variants are the reconstructions or acquisitions published with the original data. For Duke PAM, we generated them from the published fully sampled images with the authors' subsampling scheme~\citep{dispirito2021reconstructing}. For Meng et al., we added Gaussian noise to the published images. Five datasets came with human quality labels: PhotIQA~\citep{breger2026photiqa, breger2026photiqa_data} with a mean opinion score (MOS) of several experts per image, and Davoudi et al., OADAT, EFA, and PHIRE, four sub-studies of a crowd-sourced two-alternative forced-choice (2AFC) study~\citep{francis2026photoacoustic}.

\afterpage{%
\begin{landscape}
\begin{table}
\centering
\small
\setlength{\tabcolsep}{4pt}
\begin{threeparttable}
\caption{The nine datasets, grouped by difficulty tier (Section~\ref{sec:tiers}). Variants are the
versions of one object that the human and model rankings compare (number per object in
parentheses). Images include one reference per object, which carries no human
label and is excluded from the agreement analysis, leaving 352 labelled images.}
\label{tab:datasets}
\begin{tabular}{@{}l >{\raggedright\arraybackslash}p{2.7cm} >{\raggedright\arraybackslash}p{5.3cm} l r r@{}}
\toprule
Dataset & Imaging & Variants within an object & Label & Objects & Images \\
\midrule
\multicolumn{6}{@{}l}{\emph{Image-domain degradation}} \\
Meng et al.$^\dagger$ \citep{meng2024vascular} & PAM, ear vasculature & additive Gaussian noise, 1--20\% of the maximum (5)$^\ddagger$ & 2AFC, in-house & 9 & 54 \\
Duke PAM$^\dagger$ \citep{dispirito2021reconstructing} & PAM patches & pixel subsampling 2--16$\times$, nearest-neighbour upscaling (4)$^\ddagger$ & 2AFC, in-house & 10 & 50 \\
\addlinespace
\multicolumn{6}{@{}l}{\emph{Acquisition}} \\
Davoudi et al.\ \citep{davoudi2019deep, francis2026photoacoustic} & PAT, mouse cross-sections & sparse sampling, 16--256 projections (5) & 2AFC, crowd & 9 & 54 \\
OADAT \citep{ozdemir2023oadat, francis2026photoacoustic} & PAT, human forearm & sparse sampling and limited view (4) & 2AFC, crowd & 10 & 50 \\
EFA \citep{xia2018handheld, francis2026photoacoustic} & handheld PA, phantoms and in vivo & frame averaging (up to 6) & 2AFC, crowd & 8 & 52 \\
PHIRE \citep{francis2026photoacoustic} & PAT, mouse cross-sections & number of averaged frames (3) & 2AFC, crowd & 5 & 20 \\
\addlinespace
\multicolumn{6}{@{}l}{\emph{Reconstruction method}} \\
PhotIQA \citep{breger2026photiqa, breger2026photiqa_data} & PAT, phantoms & reconstruction algorithm (3) & MOS, experts & 13 & 52 \\
Digital Twin$^\dagger$ \citep{grohl2025digital} & simulated PAT & reconstruction algorithm (6) & 2AFC, in-house & 8 & 56 \\
PAM3$^\dagger$ \citep{dantuma2026pam3} & PAT, breast (MIP) & speed-of-sound model: TOF, 1SOS, 2SOS (3) & 2AFC, in-house & 12 & 48 \\
\midrule
Total & & & & 84 & 436 \\
\bottomrule
\end{tabular}
\begin{tablenotes}\footnotesize
\item $^\dagger$Labelled for this study by three raters. 2AFC labels were converted into
Bradley--Terry scores (Section~\ref{sec:labels}). $^\ddagger$Variants not part of the published
data; we generated them from the published images (Section~\ref{sec:datasets}). PAM, photoacoustic microscopy. PAT,
photoacoustic tomography. MIP, maximum-intensity projection. MOS, mean opinion score. 2AFC,
two-alternative forced choice. TOF, time of flight. 1SOS, 2SOS, one and two speeds of sound.
\end{tablenotes}
\end{threeparttable}
\end{table}
\end{landscape}}

\paragraph{Human labels}
\label{sec:labels}
For the 2AFC datasets, a quality score per variant was fitted from the comparisons of each object with a Bradley--Terry model \citep{bradley1952rank}{, as the maximum a posteriori estimate under a weak Gaussian prior, with the reference fixed at 0; the scores therefore order the variants within an object but are not comparable across objects}. For Meng et al., Duke PAM, Digital Twin and PAM3, three authors (all PA imaging experts) ranked the variants of every object in the subsets by 2AFC in the \texttt{ipasc\_iqa} annotation interface{, which inserts each variant and the reference into a ranked list by binary search, asking at each step which of two images is better} (39 objects, 934 comparisons), with each image shown on its own intensity range (min--max per image), as the models saw the images of Digital Twin and PAM3. To mimic the annotation design of Alladien et al.~\cite{francis2026photoacoustic}, the reference was part of each rater's ranked list. The Bradley--Terry scores were fitted from all three raters. These labels were collected after the single-image runs and read only at analysis time.

\paragraph{Subset selection}
\label{sec:subsets}
To limit the number of API calls, each dataset was reduced to about 50 images before any model was run, sampling whole objects with all their variants and the reference: 436 images of 84 objects in total.

\subsection{Difficulty tiers}
\label{sec:tiers}

Before analysing the results, we grouped the datasets into three tiers by where in the imaging chain the variants of an object differ:
\begin{enumerate}
  \item \textbf{Image-domain degradation} (Meng et al., Duke PAM): the formed image is degraded, by additive Gaussian noise (Meng et al.) or by pixel subsampling, which withholds real information like a sparser raster scan (Duke PAM).
  \item \textbf{Acquisition} (Davoudi et al., OADAT, EFA, PHIRE): data are withheld before reconstruction, by sparse or limited-view sampling or fewer averaged frames.
  \item \textbf{Reconstruction method} (PhotIQA, Digital Twin, PAM3): the same data are reconstructed with different algorithms or speed-of-sound models. Judging which is better requires knowledge of PA image formation.
\end{enumerate}

\subsection{Multimodal large language models}
\label{sec:models}

The eleven models (Table~\ref{tab:models}) were selected to be
\begin{enumerate}
    \item \textbf{generative, with image input}, to take an image and a prompt and answer in free text and JSON,
    \item \textbf{accessible}, as open weights or through a public API, so that others can reproduce the results,
    \item \textbf{current}, released recently at the time of the study (October 2026), and
    \item \textbf{covering the main axes}: open-weight vs proprietary (Claude, Gemini and GPT, each in a strong and a weak variant), general vs medical (Gemma vs its medical derivative MedGemma~\citep{sellergren2025medgemma}), and model size (Qwen 9B → 27B → 122B).
\end{enumerate}
We accessed the proprietary models through their providers' APIs on 30 and 31 October 2026 {for the single-image calls and on 5 November 2026 for the 2AFC calls}.

\begin{table}[h!tb]
\centering
\footnotesize
\caption{Models, identifiers and access. Open models ran locally from 4-bit quantised weights, except MedGemma 1.5 4B and Gemma 4 E4B in the 2AFC experiment (bfloat16). MoE: mixture of experts.}
\label{tab:models}
\begin{tabular}{llll}
\toprule
Model & Developer & Identifier & Access \\
\midrule
MedGemma 1.5 4B & Google & \texttt{medgemma-1.5-4b-it} & local \\
Gemma 4 E4B & Google & \texttt{google/gemma-4-e4b} & local \\
Qwen3.5 9B & Alibaba Qwen & \texttt{qwen/qwen3.5-9b} & local \\
Qwen3.6 27B & Alibaba Qwen & \texttt{qwen/qwen3.6-27b} & local \\
Qwen3.5 122B-A10B (MoE) & Alibaba Qwen & \texttt{qwen-3.5-122b} & local \\
\midrule
Claude Haiku 5.5 & Anthropic & \texttt{claude-haiku-5-5} & API \\
Claude Fable 5.1 & Anthropic & \texttt{claude-fable-5-1} & API \\
Gemini 3.8 Flash & Google & \texttt{gemini-3.8-flash} & API \\
Gemini 4 Argon & Google & \texttt{gemini-4-argon} & API \\
GPT-6.1 Sol & OpenAI & \texttt{gpt-6.1-sol} & API \\
GPT-6 Astra & OpenAI & \texttt{gpt-6-astra} & API \\
\bottomrule
\end{tabular}
\end{table}

\subsection{Single-image rating}
\label{sec:prompting}

\paragraph{Prompts}
Each model received one user message with the image followed by one of two prompts, without a system prompt:
\begin{itemize}
  \item \textbf{v1 (na\"ive):} \emph{``Please analyse this image acquired by a medical imaging
    modality. State which modality it is from, describe what you see in the image, rate the
    quality of the image on a scale from 0 - 100 and rate your own certainty on this on a scale of
    0 - 100. Return your response as a JSON formatted this way: \{modality:"", description:"",
    quality:"", certainty:""\}.''}
  \item \textbf{v2 (targeted):} \emph{``This is a photoacoustic (optoacoustic) image. It may show
    living tissue or an artificial phantom. Please describe what you see in the image, rate the
    image quality on a scale from 0 - 100 and rate your own certainty on this on a scale of 0 -
    100. Judge image quality by how well the imaged structures are depicted, considering noise,
    artefacts, resolution, contrast and the visibility of structures such as blood vessels; 0 is
    unusable and 100 is excellent. Return your response as a JSON formatted this way:
    \{"description": "", "quality": 0, "certainty": 0\}.''}
\end{itemize}
Prompt v1 asks for the modality, which tests recognition, and leaves quality undefined. Prompt v2 names the modality and defines quality, so comparing the two measures their joint effect. {The description field was not analysed.} Images were sent as 8-bit greyscale PNG files. Arrays already in $[0, 1]$ were scaled by 255, keeping the dataset's own normalisation. Other data were instead min--max normalised per image as a fallback (as per the ipasc-iqa tool convention).

\paragraph{Inference}
Sampling used temperature 0.7, top-$p$ 0.95, at most 8,192 output tokens, fixed seeds and each model's default reasoning setting, under which Qwen3.5 122B-A10B reasoned and Qwen3.5 9B and Qwen3.6 27B did not. The Claude and OpenAI APIs do not accept temperature and top-$p$ and sampled at their defaults. Unparseable answers were retried with a new seed. All models answered all 352 labelled images with both prompts, except Gemini 4 Argon with v1 (350). Five models (MedGemma 1.5 4B, Gemma 4 E4B, Qwen3.5 9B, Claude Haiku 5.5, Gemini 3.8 Flash) rated every image three times, and the median was used (\ref{app:methods}).

\subsection{Forced choice}
\label{sec:afc}

The human raters compared images, whereas the single-image rating asks for an absolute judgement. To separate the two, the models also performed the humans' task and chose the better image of every pair of variants of one object (611 pairs, references excluded){, following Zhu et al.~\cite{zhu2024twoafc}}. Each pair was shown in both orders (1,222 trials), so that a preference for one position yields a tie. The message held ``Image A:'', the first image, ``Image B:'', the second image, and the prompt, identical for all models:\\

\emph{``These are two photoacoustic (optoacoustic) images of the same object, labelled Image A and Image B. They may show living tissue or an artificial phantom. Which image has the higher image quality? Judge image quality by how well the imaged structures are depicted, considering noise, artefacts, resolution, contrast and the visibility of structures such as blood vessels. You must choose one. State the main reason for your choice, one of: noise, artefacts, resolution, contrast, structure visibility, other, and rate your own certainty on this on a scale of 0 - 100. Return your response as a JSON formatted this way: \{"better": "", "reason": "", "certainty": ""\}.''}\\

The quality definition is that of v2, and the template is empty so as not to suggest an answer. Images were rendered and sampled as before, with one repeat per trial. A Bradley--Terry model was fitted to each model's choices per object, as for the human comparisons, and its scores were analysed like the ratings. For MedGemma and Gemma, we also read the next-token probability of A against B where the model writes its choice. Scores from these probabilities cancel any position bias across the two orders. We report how often each model chose the first image and how often it chose the same image in both orders.

\subsection{Established image quality measures}
\label{sec:iqm}

The 20 image quality measures (IQMs) of \texttt{ipasc\_iqa} were computed on the same subsets. Fifteen are full-reference measures, which compare each variant with its object's reference (including PSNR, SSIM, MS-SSIM, FSIM, VIF, HaarPSI, GMSD, LPIPS and DISTS). Two are reduced-reference measures, SNR and CNR, which need signal and background regions and were available for PhotIQA, Duke PAM and five objects of Meng et al. Three are no-reference measures: total variation, BRISQUE and CLIP-IQA. Measures for which lower is better were negated, so that a positive $\tb$ means agreement with the humans. The reference is the ground truth for PhotIQA, Digital Twin, Duke PAM and Meng et al., the reconstruction with a speed of sound from full-waveform inversion for PAM3, the full-data reconstruction for Davoudi et al.\ and OADAT, and, for EFA and PHIRE, which lack a physical ground truth, the variant the crowd preferred most. The reference-based measures thus have information the models lack, and for EFA and PHIRE the reference was itself chosen with the human labels.

\subsection{Modality recognition}
\label{sec:recognition}

The modality field of all 9,153 valid v1 answers (all 436 images, references included) was matched against keyword patterns for photoacoustic or optoacoustic imaging, ultrasound, MRI, CT, optical coherence tomography, microscopy, and X-ray or angiography. Rates are computed per model and averaged over models, so that models with three repeats do not weigh more.

\subsection{Linear probe}
\label{sec:probe}

A linear probe~\citep{alain2016understanding} tested whether human quality is linearly readable from the visual representation of MedGemma 1.5 4B and Gemma 4 E4B: we mean-pooled the image tokens after their projection into the language model's embedding space and fitted a ridge regression to the human labels. Within each dataset, the probe was evaluated by five-fold cross-validation grouped by object. To test transfer, it was fitted on eight datasets and tested on the ninth (leave-one-dataset-out), with labels rank-normalised per dataset. Predictions were scored like the model ratings (Section~\ref{sec:metrics}).

\subsection{Supervised fine-tuning}
\label{sec:sft}

\paragraph{Data split}
The models were fine-tuned on the 1,165 labelled images (381 objects) outside the study subsets and tested on the subsets. Since the subsets hold whole objects, no object is in both. Such images exist only for PhotIQA (1,095), Davoudi et al.\ (30), and OADAT (40), the in-distribution test. The other six datasets, with no images (EFA, PHIRE) or no labels (the four labelled in-house) outside the subsets, form the out-of-distribution test. The loss was weighted so that every training dataset carries the same total weight (Table~\ref{tab:split}).

\paragraph{Prompt, target and loss}
Following Q-Align~\citep{wu2024qalign}, the prompt was v2 reduced to the quality question on a scale of 0 to 9:\\

\emph{``This is a photoacoustic (optoacoustic) image. It may show living tissue or an artificial
phantom. Rate the image quality on a scale from 0 - 9. Judge image quality by how well the imaged
structures are depicted, considering noise, artefacts, resolution, contrast and the visibility of
structures such as blood vessels; 0 is unusable, and 9 is excellent. Answer with the single digit
only.''}\\

The answer is a single token. The human label was min--max normalised to $t \in [0, 100]$ over the training images of its dataset (for the Bradley--Terry labels of Davoudi et al.\ and OADAT, this assumes that the references at which the scores are anchored are of similar quality across objects), and the loss was the weighted cross-entropy between the next-token distribution over the ten digits and the soft target
\begin{equation}
  q_d \propto \exp\!\left(-\frac{(d - 9t/100)^2}{2\sigma^2}\right), \qquad d = 0, \dots, 9,
\end{equation}
with $\sigma = 1$ digit, so that near misses are penalised less.

\paragraph{Training and evaluation}
LoRA adapters \citep{hu2022lora} were trained on the language model of 4-bit quantised base weights (QLoRA \citep{dettmers2023qlora}) for three epochs, with the vision encoder frozen (\ref{app:methods}). The base model and the adapter of every epoch rated all 436 subset images with the same prompt. As in Q-Align \citep{wu2024qalign}, we read the next-token probabilities $p_d$ of the ten digits instead of sampling, and scored each image by the expected digit on a 0--100 scale,
\begin{equation}
  \hat{s} = \frac{100}{9} \, \frac{\sum_d d\, p_d}{\sum_d p_d}.
\end{equation}
The main text and Table~\ref{tab:results} report epoch 3. As a baseline for what the type of variant alone reveals, we ranked each test object’s variants by the mean training label of their type (reconstruction algorithm, number of projections, or sampling geometry).

\subsection{Performance metrics}
\label{sec:metrics}

\paragraph{\texorpdfstring{Within-object Kendall $\tb$ (primary outcome)}{Within-object Kendall tau-b (primary outcome)}}
The human labels are on different scales across datasets, and the Bradley--Terry scores are comparable only within an object. Within-object $\tb$ is invariant to a per-object offset, so it tests the relative order of variants, not an absolute scale. For the Bradley--Terry datasets, only relative agreement is testable. The primary outcome therefore compares rankings within objects: for each object $o$, $\tb^{(o)}$ is Kendall's $\tau_b$ \citep{kendall1938new}, which accounts for ties, between the model scores and the human labels of its labelled variants. A model that scores all variants of an object equally gets $\tb^{(o)} = 0$, and objects whose human labels are all tied are excluded. The within-object $\tb$ of a dataset is the mean over its objects $O$,
\begin{equation}
  \taubar = \frac{1}{|O|} \sum_{o \in O} \tb^{(o)},
\end{equation}
where 1 means the human order, 0 means chance, and $-1$ indicates the reverse order. With three variants per object (PhotIQA, PHIRE, PAM3), $\tb^{(o)}$ takes few distinct values, so these estimates are coarse.

\paragraph{Pooling and confidence intervals}
The within-object $\tb$ was pooled across datasets as the mean over all 84 labelled objects, so each dataset contributes in proportion to its number of objects. 95\% confidence intervals are percentile intervals of a bootstrap \citep{efron1993introduction} that resamples whole objects 2,000 times.

\paragraph{Inter-rater agreement}
Every dataset keeps its individual raters' labels: five ratings per image for PhotIQA, one set of comparisons per crowd annotator, and one per in-house rater. For each rater, we computed the within-object $\tb$ between their labels and the pooled labels of all others (leave one rater out), averaged over raters per object, then over objects, and pooled like the model scores. A model at this human level agrees with the panel as well as a typical panel member does. The models are scored against all raters and a rater against all but one, so the two comparisons are not equally noisy.

\paragraph{Comparison with the human level}
To compare a model with the human level, we bootstrapped the mean per-object difference between its $\tb$ and the human level, resampling the same objects for both, and called the two equivalent if the 95\% confidence interval of the difference lay within $\pm 0.10$. {The margin corresponds to the spread among the raters themselves: within a dataset, the interquartile range of the individual raters' leave-one-out agreement ranged from 0.02 to 0.27, with a median of 0.11 over the nine datasets. A model within this margin thus deviates from the panel no more than typical raters deviate from each other.} On PhotIQA, whose mean opinion scores share one scale across objects, we also computed Kendall $\tb$ over all 39 labelled images, which tests an absolute scale, with the same object bootstrap and the human level as each rater against the mean of the others.

{\paragraph{Comparison between models}
To test whether the proprietary models agreed better than the open models, we took per object the difference between the mean $\tb$ of the six proprietary and the five open models, and bootstrapped its mean over objects as above, with a two-sided bootstrap $p$-value. Pairs of models were compared by their per-object differences in $\tb$ with a Wilcoxon signed-rank test, Holm-corrected over the 55 pairs of each condition.}

{\paragraph{Agreement by human consensus}
For every pair of labelled variants of an object, we determined the human consensus as the share of raters whose labels agree with the pooled opinion. Pairs were subsequently classified as unanimous (all raters agree), majority (at least two thirds agree) or split, and we computed the share of forced-choice trials in which a model chose the image the humans preferred.}

\section{Results}
\label{sec:results}

\subsection{MLLMs rarely recognise photoacoustic images}
\label{sec:res_recognition}

\begin{figure*}[h!tb]
\centering
\includegraphics[width=\textwidth]{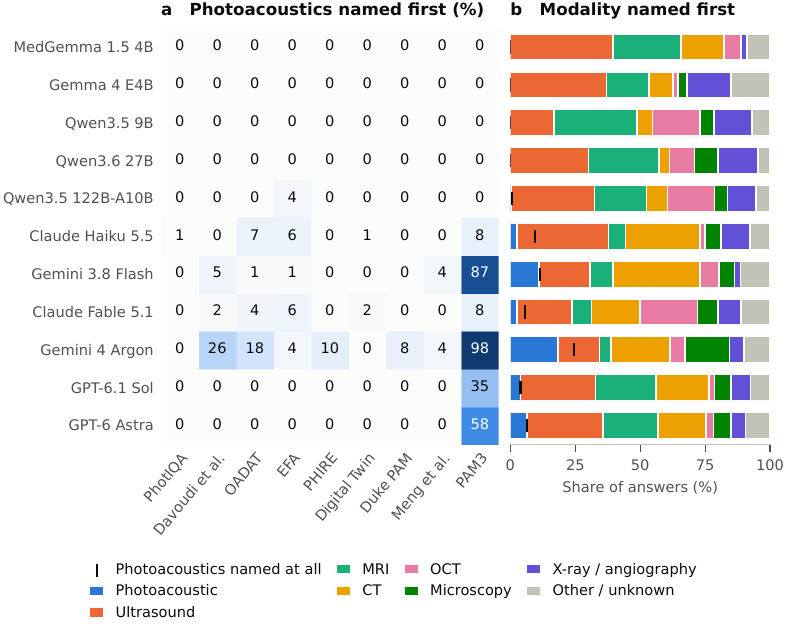}
\caption{\textbf{Modality recognition with the na\"ive prompt (v1).} (a) Share of answers that name
photoacoustics as the first modality, per model and dataset. (b) The modality named first, over
all datasets. The black tick marks the share of answers that name photoacoustics anywhere.}
\label{fig:recognition}
\end{figure*}

When asked to name the modality without a hint (v1), the models named photoacoustics first in 4.1\% of their answers and anywhere in 5.6\% (mean over models, Fig.~\ref{fig:recognition}). The most frequent modalities were ultrasound (28.6\% of all answers), MRI (17.8\%), and CT (17.8\%). The open models almost never named photoacoustics (0\% for the four smaller models, 0.5\% for Qwen3.5 122B-A10B), and MedGemma did no better than the general models. Among the proprietary models, the rate ranged from 2.5\% (Claude Fable 5.1) to 18.4\% (Gemini 4 Argon).

Recognition was highest on PAM3, where the Gemini models named photoacoustics first for 87\% (Flash) and 98\% (Argon) of the breast images and the GPT models for 35\% and 58\%. Elsewhere, only Gemini 4 Argon reached 10\% (Davoudi et al.\ 26\%, OADAT 18\%, PHIRE 10\%). {Recognition did not improve agreement: for no proprietary model did its within-object agreement under v1 differ between objects it recognised as photoacoustic in at least one answer and objects it did not (differences in $\tb$ from $-0.17$ to $+0.15$, all confidence intervals including zero).}

\subsection{Rating single images: agreement depends on the degradation more than on the model, prompt or size}
\label{sec:res_quality}

\begin{figure*}[h!tb]
\centering
\includegraphics[width=\textwidth]{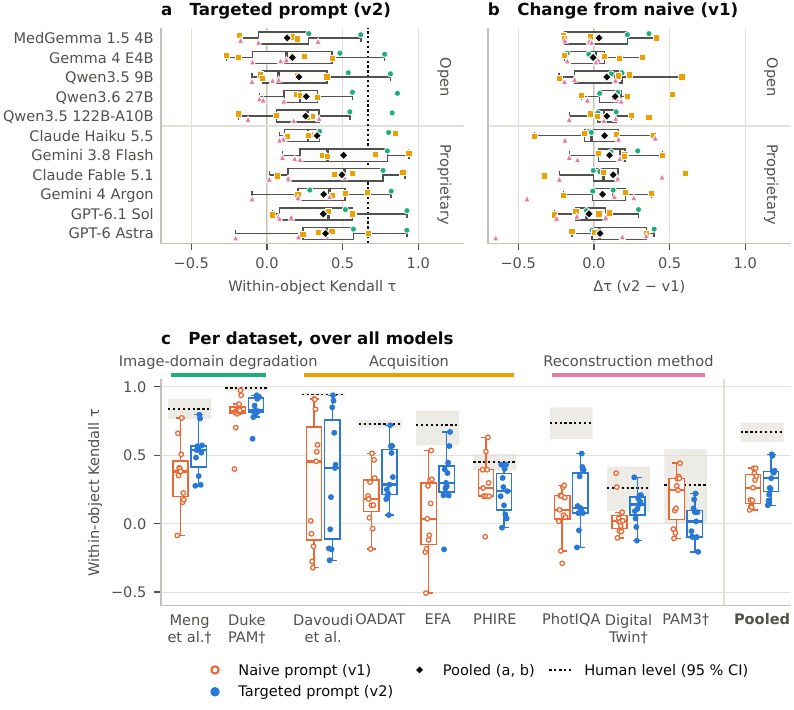}
\caption{\textbf{Agreement of the single-image ratings with the human labels} (within-object Kendall
$\tb$). (a) Targeted prompt (v2), per model: the box spans the nine datasets, each marker is one
dataset coloured and shaped by its tier, and the diamond is pooled over all 84 objects.
(b) Change from the na\"ive prompt (v1) to v2, in the same layout. (c) Per dataset, grouped by tier:
boxes over the eleven models for v1 (orange, open markers) and v2 (blue, filled markers). The last
column is pooled. The dotted line is the human level (one rater against the others), with its 95\% CI shaded. $^\dagger$Labelled for this paper.}
\label{fig:prompting}
\end{figure*}

\paragraph{Overall agreement}
Pooled over all datasets, the open models agreed weakly with the human quality order (v2: $\tb$ = 0.13 for MedGemma to 0.26 for Qwen3.6 27B and Qwen3.5 122B-A10B) and the proprietary models moderately (0.33 for Claude Haiku 5.5 to 0.51 [0.40, 0.61] for Gemini 3.8 Flash, Fig.~\ref{fig:prompting}a and Table~\ref{tab:results}). All stayed below the human level of 0.67 [0.60, 0.74], by 0.16 [0.06, 0.26] (Gemini 3.8 Flash) to 0.54 (MedGemma). Across objects on the PhotIQA dataset, which tests an absolute scale, each rater agreed with the others at 0.75 [0.68, 0.81] and the best model at 0.44 [0.29, 0.61] (Claude Fable 5.1). The models were not equally consistent: repeated ratings of the same image agreed closely for the two proprietary models with repeats (Spearman $\rho$ = 0.90--0.94 between repeats) and moderately for the open models (0.51--0.72), but using a single repeat instead of the median changed the pooled $\tb$ by at most 0.10 (\ref{app:methods}). {The proprietary models agreed better than the open models by 0.21 [0.13, 0.28] with v2 ($p < 0.001$), most clearly for acquisition changes (0.38 [0.25, 0.51]) and not significantly for reconstruction methods (0.11 [$-0.02$, 0.24]). Of the 55 pairs of models, eleven differed significantly with v2. Gemini 3.8 Flash and Claude Fable 5.1 agreed better than each of the four smaller open models, and both GPT models better than MedGemma 1.5 4B. Among the proprietary models, only Gemini 3.8 Flash and Claude Haiku 5.5 differed, and Qwen3.5 122B-A10B differed from no other model.}

{\paragraph{Absolute scale}
On PhotIQA, whose MOS share one scale across objects, the models' scores were not calibrated. When mapping MOS from 1--5 to 0--100, their mean scores were offset from the MOS by $-24$ to $+26$ points, depending on the model and prompt. With prompt template v2, five models compressed the score range, producing an interquartile range of 10 to 17 points against 33 for the MOS. An affine mapping from score to MOS, fitted leave-one-object-out, predicted the MOS at most 21\% better than the mean MOS (GPT-6 Astra), and for most models by less than 5\%.}

\begin{figure*}[h!tb]
\centering
\includegraphics[width=\textwidth]{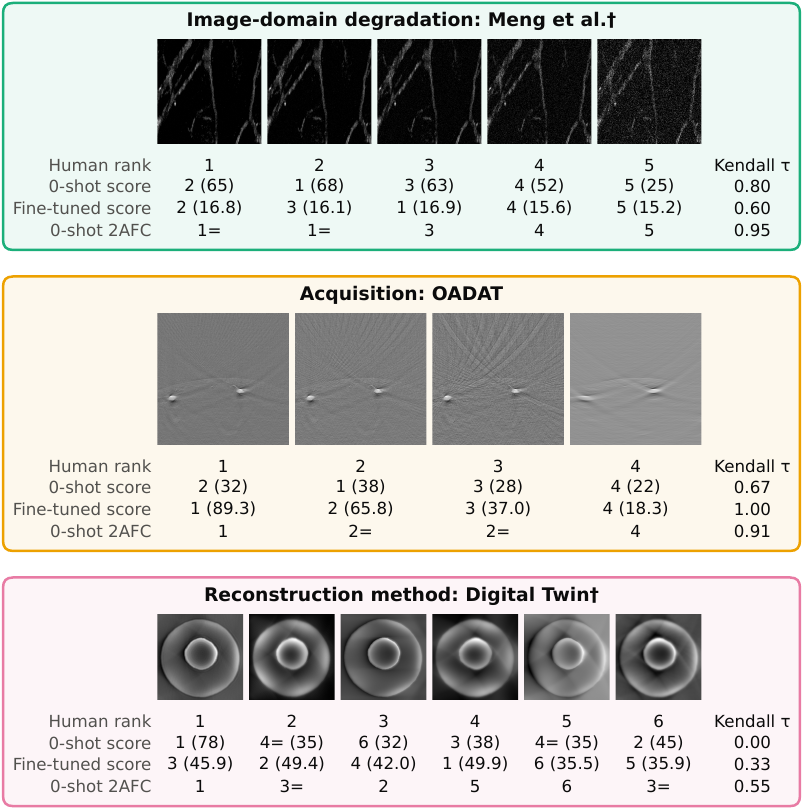}
\caption{\textbf{One object per tier, with its images in the human quality order (best on the left).} Under each image are its human rank and the ranks given by Gemini 3.8 Flash rating the image alone, by MedGemma 1.5 4B after fine-tuning, and by Gemini 3.8 Flash choosing between pairs. Tied ranks are marked with =. The last column gives, for the shown object only, the Kendall $\tb$ between each row's ranks and the human ranks. $^\dagger$Labelled for this paper.}
\label{fig:examples}
\end{figure*}

\paragraph{Difficulty gradient}
Agreement followed the difficulty tiers (Fig.~\ref{fig:prompting}c). For image-domain degradations, it was high: on Duke PAM every model reached $\tb \geq 0.62$ (median 0.83), and on Meng et al.\ the median was 0.54. For acquisition changes, the medians were 0.24--0.41, with a wide spread on Davoudi et al., where the open models failed ($-0.27$ to 0.19) and the proprietary models succeeded (0.41 to 0.94). For reconstruction methods, the medians were 0.11 (PhotIQA), 0.14 (Digital Twin) and 0.02 (PAM3). No model exceeded 0.34 on Digital Twin and PAM3, and three proprietary models reached 0.39 to 0.51 on PhotIQA. The human raters followed the same tiers (mean agreement 0.91, 0.71 and 0.43) and agreed least on Digital Twin (0.26) and PAM3 (0.28). Figure~\ref{fig:examples} shows one typical object per tier.

\begin{figure*}[h!tb]
\centering
\includegraphics[width=\textwidth]{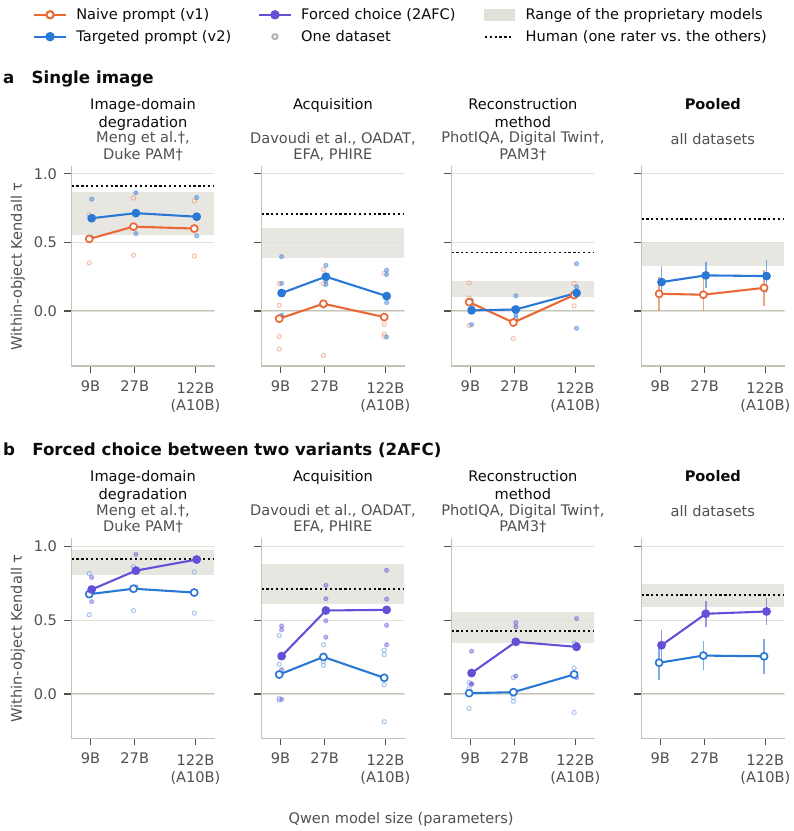}
\caption{\textbf{Agreement of the Qwen models by parameter count.} (a) Single images, with v1 (orange) and v2
(blue). (b) 2AFC (purple), with v2 (blue, open markers) for comparison. Per tier, the line is the
mean within-object $\tb$ over the tier's datasets and the faint markers are the single datasets.
The pooled panels show 95\% bootstrap confidence intervals. The grey band is the range of the
proprietary models, with v2 in (a) and in 2AFC in (b). $^\dagger$Labelled for this paper.}
\label{fig:scale}
\end{figure*}

\paragraph{Prompting}
Naming the modality and defining quality (v2) raised the pooled agreement by a median of only 0.07 over models (Fig.~\ref{fig:prompting}b): by 0.04 to 0.14 for eight models, barely for MedGemma (+0.03) and Gemma 4 E4B ($-0.01$), and not for GPT-6.1 Sol ($-0.03$). {The change was significant only for Qwen3.6 27B (+0.14 [0.03, 0.26]) and Claude Fable 5.1 (+0.13 [0.01, 0.23]).} Per dataset, the change varied in sign, with a median of +0.06 over model--dataset pairs.

\paragraph{Model size}
Within the Qwen family, agreement grew little with size (Fig.~\ref{fig:scale}a): pooled with v2, Qwen3.5 9B, Qwen3.6 27B and Qwen3.5 122B-A10B reached 0.21 [0.09, 0.33], 0.26 [0.17, 0.36] and 0.26 [0.13, 0.37]. Per tier, all three lay within the range of the proprietary models for image-domain degradations (0.68--0.71 against 0.55--0.87), below it for acquisition changes (0.11--0.25 against 0.38--0.61), and, like the proprietary models, close to zero for reconstruction methods (0.01--0.13 against 0.10--0.22). For the absolute rankings, our results show no clear benefit of scale, but do not rule one out for larger or different models.

\subsection{Choosing between two images, some proprietary models reach the human level}
\label{sec:res_afc}

\begin{figure*}[h!tb]
\centering
\includegraphics[width=\textwidth]{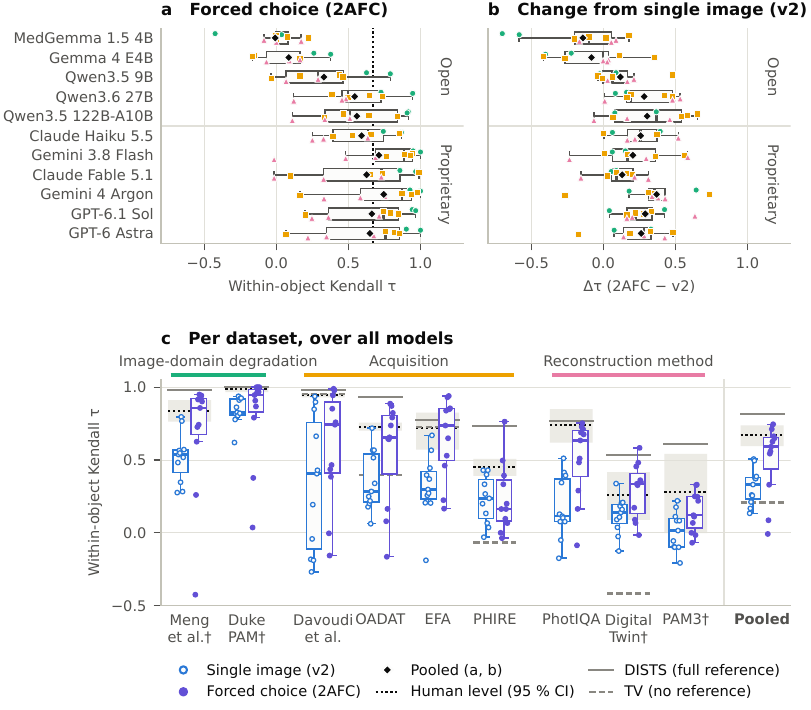}
\caption{\textbf{Agreement of the forced choice between two variants of one object (2AFC)} with the human labels (within-object Kendall
$\tb$), in the layout of Fig.~\ref{fig:prompting}. (a) 2AFC, per model. (b) Change from the single-image rating with v2. (c) Per dataset, grouped by tier:
boxes over the eleven models for the single image (v2, blue, open markers) and 2AFC (purple, filled markers), with the best full-reference (DISTS, solid grey) and no-reference measure (total variation, dashed grey). Total variation lies below the axis on Duke PAM ($-1.00$). The dotted line is the human level, with its 95\% CI shaded. $^\dagger$Labelled for this paper.}
\label{fig:afc}
\end{figure*}

\paragraph{Proprietary models}
Choosing the better of two variants (2AFC), the six proprietary models agreed with the human order at a pooled $\tb$ of 0.59 [0.50, 0.67] (Claude Haiku 5.5) to 0.75 [0.65, 0.83] (Gemini 4 Argon), all with confidence intervals that include the human level (Fig.~\ref{fig:afc}a). Paired over the same objects, the difference from the human level lay within $\pm 0.10$ for GPT-6.1 Sol ($-0.01$ [$-0.07$, 0.05]) and GPT-6 Astra ($-0.02$ [$-0.10$, 0.05]), and the Gemini models were at least non-inferior (Flash 0.04 [$-0.05$, 0.12], Argon 0.08 [0.00, 0.15]). For Claude Fable 5.1 ($-0.04$ [$-0.12$, 0.02]) equivalence was not shown and Claude Haiku 5.5 ($-0.08$ {[$-0.16$, $-0.01$]) was below the human level}. Across the six proprietary models, agreement in 2AFC was a median of 0.26 higher than for single images with v2 (Fig.~\ref{fig:afc}b). Averaged over the six models, they matched the human level tier by tier: 0.93 against 0.91 for image-domain degradations, 0.69 against 0.71 for acquisition and 0.42 against 0.43 for reconstruction methods (Fig.~\ref{fig:afc}c). {Their agreement followed the consensus among the raters: they chose the image the humans preferred in 82--94\% of pairs on which all raters agreed ($n = 271$), in 78--90\% of pairs on which at least two thirds agreed ($n = 294$), and in 42--64\% of split pairs ($n = 44$).} Notably, on PHIRE, five of the six stayed below the human level (0.07–0.39 against 0.45). Position hardly mattered: they chose the first image in 43--56\% of trials and the same image in both orders for 73--91\% of pairs. They agreed with the humans better than every no-reference measure, and the best of them matched or exceeded DISTS on five datasets (Duke PAM, Davoudi et al., EFA, PHIRE, Digital Twin).

\paragraph{Open models}
Among the open models, the gain grew with size (Fig.~\ref{fig:scale}b), {also within one generation (Qwen3.5 9B to 122B-A10B). Over all eleven models, the gap between proprietary and open models widened from 0.21 with v2 to 0.36 [0.30, 0.42] in 2AFC ($p < 0.001$), and was significant in every tier. Of the 55 pairs of models, 36 differed significantly in 2AFC, among the proprietary models mainly through Gemini 4 Argon, which agreed better than GPT-6.1 Sol, GPT-6 Astra, Claude Fable 5.1 and Claude Haiku 5.5.} Qwen3.5 9B reached 0.33 [0.23, 0.43], Qwen3.6 27B 0.54 [0.46, 0.63] and Qwen3.5 122B-A10B 0.56 [0.47, 0.65], 0.12, 0.28 and 0.30 above their single-image agreement but below the human level (by 0.13 [0.04, 0.22] and 0.11 [0.03, 0.20] for the two larger ones). The two larger models came close to it for image-domain degradations (0.84 and 0.91 against 0.91), less so for acquisition (0.57 against 0.71) and reconstruction methods (0.35 and 0.32 against 0.43). The step from 9B to 27B also changes the model generation (Qwen3.5 to Qwen3.6){, and Qwen3.5 122B-A10B is a mixture of experts with 10 billion active parameters.} The three Qwen models chose the same image in both orders for 59\%, 62\% and 65\% of pairs, and the two larger ones chose the first image in only 34\% and 36\% of trials. The two 4-billion-parameter models mostly chose by position: Gemma 4 E4B chose the first image in 9\% of trials and MedGemma 1.5 4B in 86\%, both choosing the same image in both orders for only 18\% of pairs. Their agreement was at chance (Gemma 0.09 [$-0.00$, 0.18], MedGemma $-0.01$ [$-0.09$, 0.07]), below their single-image agreement, and stayed low when scored by the answer probabilities (0.21 and 0.04). On Meng et al., MedGemma preferred the noisier image ($-0.42$ [$-0.66$, $-0.19$]). MedGemma often declined to choose and needed 3.3 attempts per valid answer.

{\paragraph{Severity within datasets}
Five datasets vary one physical parameter: the added noise (Meng et al.), the subsampling factor (Duke PAM), the number of projections (Davoudi et al.), the number of sensor elements (OADAT) and the number of averaged frames (EFA). Within each, geometry and anatomy are fixed, so the order of the variants is known physically, and the human labels followed it (accuracy 0.99 for neighbouring levels). Pooled over the five datasets, the proprietary models chose the less degraded image in 75--94\% of pairs of neighbouring levels and in 91--100\% of pairs two or more levels apart. The Qwen models rose from 61--68\% to 78--88\%, but Gemma 4 E4B and MedGemma 1.5 4B stayed at chance.}

\paragraph{Stated reasons}
The reasons the models gave for their choices followed the degradation (shares of trials, averaged over the eleven models). Noise dominated for the added noise of Meng et al.\ (82\%) and the fewer averaged frames of EFA (62\%) and PHIRE (41\%), resolution (38\%) and structure visibility (36\%) for the pixelated Duke PAM images, and artefacts for the sparse sampling of Davoudi et al.\ (45\%) and OADAT (43\%). For reconstruction methods, no reason exceeded 28\%{, and the reason did not indicate whether a choice was right: the proprietary models chose correctly in 58--76\% of these trials whatever reason they gave, against 92--96\% for image-domain degradations when they named noise, resolution or structure visibility}. Over all datasets, 13\% of the answers named none of the listed reasons.

{\paragraph{Self-reported certainty}
In the forced choice, the self-reported certainty of proprietary models could meaningfully order their answers by reliability: it separated choices that agreed with the humans from those that did not (area under the ROC curve 0.72--0.81) and predicted whether a model chose the same image in both orders (0.79--0.94). For the open models, however, it was barely informative (0.50--0.66 and 0.57--0.69). It must be stated, though, that the self-reported certainty was far from a calibrated confidence, as the values did not match the accuracy. The Claude models were right in 94--99\% of choices for which they reported a certainty of 80--90, whereas the Qwen models reported a median certainty of 90--95 at an accuracy of 63--73\%. For single images, self-reported certainty carried no information about agreement (Spearman correlation with the within-object $\tb$ over objects, $-0.27$ to $+0.26$).}

\subsection{Without a reference, the best MLLMs agree with humans better than most established image quality measures}
\label{sec:res_iqm}

The full-reference measures agreed with the humans far better than any MLLM rating single images: pooled $\tb$ = 0.70 (VIF) to 0.81 (DISTS), against 0.10--0.40 for the MLLMs with v1 and 0.13--0.51 with v2, and thus at or above the human level (0.67). The reduced-reference CNR and SNR reached 0.84 and 0.82 on their three datasets. Per dataset, the best prompted model (the maximum over models and both prompts, an upper bound) matched or exceeded PSNR on Duke PAM (0.97 against 0.93), Davoudi et al.\ (0.94 against 0.91) and PHIRE (0.63 against 0.33), but stayed below DISTS everywhere, most of all on PhotIQA (0.51 against 0.77) and OADAT (0.72 against 0.93). 

Choosing between two variants (Section~\ref{sec:res_afc}), the proprietary models came closer, at 0.59--0.75 pooled, with Gemini 4 Argon above the pixel-based measures (PSNR 0.72, SSIM 0.73) but below DISTS, without the reference these measures need.

{ On the two datasets with a ground truth (PhotIQA and Digital Twin), we compared three verdicts for every pair of variants of an object: the human preference, the forced choice of the majority of the six proprietary models, and a fidelity verdict, the majority vote of five full-reference measures (PSNR, SSIM, MS-SSIM, HaarPSI and VIF) against the ground truth. On PhotIQA, the humans preferred the more faithful image in 36 of 37 pairs, and in the one exception, the models sided with the humans. On Digital Twin, humans and fidelity agreed in only 86 of 120 pairs (72\%). Of the 34 pairs where they disagreed, the models sided with the humans in 20 and with fidelity in 11, and were undecided in 3. Where perceptual preference and physical fidelity diverged, the models thus mostly followed the human preference and judged the appearance of an image and not the quantitative accuracy.}

No-reference IQA measures on average did worse than the models: total variation (TV, 0.21), BRISQUE (0.18), and CLIP-IQA (0.02) agreed less with the humans than the median MLLM with v2 (0.33). It has to be noted that TV was strongly dataset-dependent: its average is pulled down partly by a perfect inversion on Duke PAM ($-1.00$), whereas it exceeded every single-image MLLM on PhotIQA (0.77), Davoudi et al.\ (0.96), Meng et al.\ (0.98), and EFA (0.72). On average, the best MLLMs are nonetheless the most human-aligned no-reference method tested, yet well below the reference-based measures and the human level.

\subsection{Probing and fine-tuning recover quality within, but not across, datasets}
\label{sec:res_adaptation}

\paragraph{Linear probe}
The probe on the projected vision features recovered the human order within most datasets (Table~\ref{tab:results}): $\tb \geq 0.7$ on six of nine datasets for both models, and 1.00 on Davoudi et al.\ and Duke PAM. The exceptions, Digital Twin (MedGemma 0.45, Gemma 0.43), PAM3 (0.44, 0.67) and PHIRE (0.60, 0.07), are the three datasets on which the human raters agreed least (0.26, 0.28, 0.45). Fitted on the other eight datasets (leave-one-dataset-out), the probe transferred poorly and inconsistently ($-0.61$ to 0.83 for MedGemma, $-0.40$ to 0.77 for Gemma). The vision features thus suffice to order the variants within a dataset when its labels are given.

\begin{figure}[h!tb]
\centering
\includegraphics[width=0.8\textwidth]{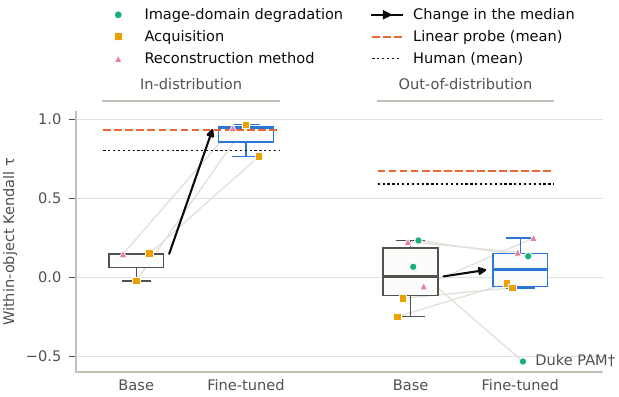}
\caption{Fine-tuning of MedGemma 1.5 4B and Gemma 4 E4B. Within-object $\tb$ of the base model and
after three epochs of LoRA fine-tuning, for the datasets with training images (in-distribution)
and without (out-of-distribution). Each marker is one dataset averaged over the two models, and
the arrow connects the medians. The dashed line is the mean within-dataset probe performance, the dotted line the mean human level. $^\dagger$Labelled for this paper.}
\label{fig:probe_sft}
\end{figure}

\paragraph{Fine-tuning}
{Fine-tuning fitted the training distribution and did not generalise beyond it. It} raised the pooled agreement from 0.05 to 0.38 [0.24, 0.51] for MedGemma and from 0.06 to 0.29 [0.14, 0.44] for Gemma (epoch 3). Averaged over the two models per dataset (Fig.~\ref{fig:probe_sft}), the gain came almost entirely from the in-distribution datasets, where the median rose from 0.15 to 0.95, close to the within-dataset probe (0.93). The type-of-variant baseline reached 0.77 on PhotIQA and 0.93 on Davoudi et al.\ and OADAT, and only on PhotIQA did fine-tuning exceed it. {On Davoudi et al.\ and OADAT, the models could thus have learned the type of variant rather than a sense of quality.} On the out-of-distribution datasets, the median barely changed (0.01 to 0.05), although the within-dataset probe reached 0.67. Two of them changed markedly: on PAM3, MedGemma improved from 0.00 to 0.44 [0.17, 0.67], and on Duke PAM, agreement reversed for both models, from $-0.27$ to $-0.53$ (MedGemma) and from 0.40 to $-0.53$ (Gemma).

\section{Discussion}
\label{sec:discussion}

\paragraph{Clinical use needs an absolute judgement of a single image}
{As PAI moves towards clinical use~\citep{park2025clinical}, for example in breast~\citep{lin2018single} and vascular imaging~\citep{huynh2025fast},} quality must be judged on the image just acquired, usually without a reference or a second version to compare with, and therefore on an absolute scale. On this task, current MLLMs fall short: the best agreed with the human order at a pooled $\tb$ of 0.51, below {the within-object agreement between raters} (0.67), and none came close to the human level on every dataset. They are nonetheless the most human-aligned no-reference method tested: the established no-reference measures reached only 0.02--0.21. The full-reference measures matched the human level but would not be usable at bedside. {The inference times observed in this study would allow bedside use, though not real-time feedback. A single-image rating took a median of 2--6\,s through the APIs and 2--7\,s for the small open models on a consumer GPU, which would suffice for a quality check after each acquisition.}

\paragraph{The models can compare, but lack an absolute scale}
Given a second variant of the same object, some proprietary models reached the human level, pooled and tier by tier, regardless of the order of the images. {We thus believe that they perceive the same quality differences that also drive human judgement, and that the single-image rating lacks an anchor~\citep{zhu2024compare2score}.} The established measures show the same pattern, with 0.70--0.81 with a reference and 0.02--0.21 without. Since the raters of all datasets but PhotIQA compared images, the human level is itself a relative judgement. PhotIQA shows that the absolute task is feasible: its experts rated single images and agreed at 0.75 (Kendall $\tau_b$ across all images), whereas the best model, Claude Fable 5.1, reached 0.44. {On the same images, the proprietary models agreed with the experts within objects at 0.63--0.75 in 2AFC, against 0.08--0.51 for single images, so the advantage of the forced choice does not stem from matching the pairwise task of most raters. Part of it may come from the aggregation, as each image enters several pairs in both orders.} Unlike the single-image rating, the ability to compare grew with {the size of the Qwen models, although it must be noted that generation and architecture also changed between them.} The Qwen models rose from 0.33 (9B) to 0.54 (27B) and 0.56 (122B-A10B) in 2AFC, against 0.21--0.26 for single images. The two 4-billion-parameter models could not compare at all and chose by position.

\paragraph{MLLMs do not know photoacoustics}
No model reliably recognised PA images. Most took them for ultrasound, MRI or CT, and unsurprisingly, the medical fine-tune MedGemma did no better than the general models, as medical-specialised models did no better than general ones on the medical image quality tasks of MedQ-Bench~\citep{liu2025medqbench}. {Our results thus extend two findings of MedQ-Bench to PAI: MLLMs rate image quality below human experts, and medical specialisation does not help.} That recognition concentrated on PAM3 suggests that breast PA tomography projections are typical PA images, whereas the phantoms of many other datasets may resemble other modalities. {Recognition, however, did not improve agreement (Section~\ref{sec:res_recognition}), and two further results suggest that the models rely on generic image cues rather than on knowledge of PA image formation. First, for reconstruction methods, the reason a model gave for its choice did not indicate whether the choice was right: the proprietary models chose correctly in 58--76\% of trials whatever reason they gave, against 92--96\% for image-domain degradations when they named noise, resolution or structure visibility (Section~\ref{sec:res_afc}). Second, where human preference and physical fidelity diverged on Digital Twin, the models sided more often with the humans than with fidelity (Section~\ref{sec:res_iqm}), so they judge what is visible, not the accuracy of the reconstructed absorber distribution. Judging reconstruction artefacts requires knowing which structures a reconstruction method can create or suppress, and this is where the models, like the human raters, were least reliable. Their success in the forced choice thus reflects the perception of visible degradation rather than an understanding of PA imaging.}

\paragraph{Our data contained an inherent difficulty gradient for both models and humans}
We find that agreement depended on the kind of degradation more than on the model, its size, or the prompt. Every model ordered pixelation and noise better than chance in a single-image setting, for which generic image statistics suffice. Duke PAM shows the loss directly as pixelation, and all models performed well, whereas on Davoudi et al., where it appears as reconstruction streaks, only the proprietary models succeeded. What matters thus seems to be how directly the information loss shows in the image, not how much is lost. {Within a dataset, however, where geometry and anatomy are fixed, more loss did make the choice easier. This could indicate that the models respond to the degradation itself, not only to how a dataset looks.}  Agreement was lowest for reconstruction methods, but this tier is hard for humans too: the raters agreed at only 0.26 on Digital Twin and 0.28 on PAM3, and in 2AFC the proprietary models agreed with them as well as they agreed with each other (0.42 against 0.43). {For the human raters, part of this effect was already established: in the crowd study from which four of our datasets come~\citep{francis2026photoacoustic}, agreement was near perfect for sparse sampling and only moderate for PHIRE. Our results confirm this and show that the MLLMs follow it too, and the in-house datasets extend it to image-domain degradations and reconstruction methods.} We conclude that, where raters barely agree, the human level is a noise floor rather than a ceiling, and Gemini 4 Argon exceeded it by a large margin on Digital Twin (0.58 [0.42, 0.75]).

\paragraph{Supervision can improve in-distribution quality rating of single images}
Given a dataset's labels, a linear read-out of the frozen vision features of a 4-billion-parameter model orders its variants as well as humans do, even where the prompted model was at chance, and fine-tuning reaches the same level in distribution. On Davoudi et al.\ and OADAT, this order follows from the type of variant alone, whereas on PhotIQA, with 1,095 training images, fine-tuning learned an absolute scale beyond the reconstruction algorithm. Probe failure coincided with inter-rater disagreement, so label noise may limit it there. {On natural images, low-level features were found to be weakened during vision--language alignment, and fine-tuning the vision encoder restored distortion recognition~\citep{li2025investigate}. For PA images, our results point to two limitations. Within a dataset, the human order was linearly present after the projection into the language model, even where the prompted model was at chance, and fine-tuning only the language model reached the same level. Part of the loss thus arises when the language model turns the features into a rating. Across datasets, however, neither the probe nor fine-tuning transferred, suggesting that the features carry no quality signal common to all datasets, and, as on natural images, part of the limitation may lie in the visual representation itself. Where the type of variant determines the order, the probe may also read the variant rather than its quality. Supplying image measurements as text, which improved zero-shot quality assessment of low-dose CT~\citep{basim2026measurement}, could bypass both.} Supervised fine-tuning also learned dataset-specific features and did not transfer, even reversing the human order on undersampled microscopy. {As for natural images \citep{wu2024qbench, wu2024qalign}, supervision helps in distribution, but three training datasets were not enough for it to generalise. Future work should fine-tune on many more labelled PA datasets, possibly adapting the vision encoder as well, since the quality information it provides did not transfer between datasets.}

\paragraph{Limitations}
With about 50 images per dataset, the per-dataset estimates have wide confidence intervals. The open models ran 4-bit quantised for single images, and the proprietary models are versioned services that may change, and two APIs did not accept all sampling settings. In 2AFC, MedGemma and Gemma ran unquantised so that their next-token probabilities could be read. We {reported} only two single-image prompts, which differ in more than one respect, and one 2AFC prompt, all without few-shot examples or structured output. As such, we did not conduct a prompt-engineering sub-study, and more tailored prompts could do better~\cite{ismithdeen2025promptception}. For this study, the reference labels are perceptual preferences, not task-based or diagnostic judgements, which is an open issue in the assessment of the image quality of photoacoustic images. {The models and the in-house raters saw each image of Digital Twin and PAM3 on its own intensity range. With one range shared by all variants of an object, the forced choices of the Qwen models changed for 3--14\% of pairs, about as often as when the published run was repeated with another sampling seed, and their agreement did not change beyond this sampling variability (Qwen3.6 27B, 0.00 [$-0.24$, 0.28]). With only 20 objects we cannot exclude small effects and we did not test the effects on the proprietary models.} It should also be noted that the reference-based classical IQA measures see the ideal reference, which for EFA and PHIRE was chosen by the crowd, and this could favour them over the 2AFC setting. Finally, supervised fine-tuning was conducted on two small open models, and OADAT and Davoudi et al.\ share their projection counts between training and test objects, so the in-distribution gain could also be explained through better recognition of the variant rather than judging its quality. We adjusted the read-out to a single digit for training, which differs from that of the prompted ratings, so the base-model values of the two experiments differ and start on average from an even lower baseline. {On Digital Twin, more than a quarter of the pairs showed human preference against physical fidelity, so the perceptual labels used here do not measure the accuracy of the reconstructed absorber distribution. We did not test whether the ratings are robust to small rotations or translations of the image. Whether the models notice the loss of clinically relevant structures, such as small vessels, would require a task-based test that we did not perform.}

\section{Conclusion}
\label{sec:conclusion}

On-site clinical image quality assessment requires absolute judgement of quality on a single image. Current MLLMs perform poorly when rating single images compared to human judgement, reliably only for generic degradations such as noise. Neither a targeted prompt nor a larger model changes this. In a 2AFC task with a second version of the same object, some proprietary models reach human-level performance, and larger open models already come close, suggesting the current limitation is the lack of an absolute anchor rather than general perception of quality. We find that supervised fine-tuning restores the within-object order within its training datasets but does not yet generalise. Large proprietary MLLMs can therefore already support comparative assessment in PAI, such as choosing between reconstructions, whereas their absolute ratings of single images need fine-tuning and validation before clinical use. We believe that community-wide efforts are needed to build the large annotated datasets to achieve generalisable single-image image quality assessment in PAI.

\section*{CRediT authorship contribution statement}
\textbf{Janek Gr\"ohl:} Conceptualization, Methodology, Software, Formal analysis, Resources, Data curation, Writing (original draft), Writing (review and editing), Visualization, Supervision. \textbf{Bruna Cotrufo:} Methodology, Software, Investigation, Resources, Data curation, Writing (review and editing). \textbf{Rakshana Murugan:} Methodology, Resources, Data curation, Writing (review and editing). \textbf{Francis Kalloor Joseph:} Writing (review and editing), Supervision. \textbf{Kristen Meiburger:} Conceptualization, Investigation, Writing (review and editing), Supervision. All authors have read and agreed to the published version of the manuscript.

\section*{Declaration of competing interest}
The authors declare no competing interests.

\section*{Declaration of generative AI and AI-assisted technologies in the manuscript preparation
process}

During the preparation of this work, the authors used Claude Code (Anthropic) to assist in the writing of analysis and figure code. The authors further used Claude Opus 5.5 during manuscript writing for reviewing and language editing. The authors take full responsibility for the content of the published article.

\section*{Funding}

This work did not receive third-party funding.

\section*{Data availability}
The image datasets are publicly available from their sources (Table~\ref{tab:datasets}). The code and data to reproduce this work, including the human annotations collected for this study, will be made available on publication at \url{https://github.com/GroehlLab/PAI_MLLM}.

\section*{Acknowledgements}
The authors have no acknowledgements.

\bibliographystyle{elsarticle-num}
\bibliography{references}

@article{beard2011biomedical,
  title   = {Biomedical photoacoustic imaging},
  author  = {Beard, Paul},
  journal = {Interface Focus},
  volume  = {1},
  number  = {4},
  pages   = {602--631},
  year    = {2011},
  doi     = {10.1098/rsfs.2011.0028}
}

@article{lopez2026real,
  title={Real-time quality control in optoacoustic mesoscopy for enhancing data quality and standardization in clinical studies},
  author={Rojas L{\'o}pez, Mar{\'\i}a Bego{\~n}a and Gehmeyr, Manuel and Nitkunanantharajah, Suhanyaa and Prei{\ss}l, Hubert and Vosseler, Andreas and Jumpertz von Schwartzenberg, Reiner and Birkenfeld, Andreas L. and Katsouli, Nikoletta and Fasoula, Nikolina-Alexia and Karlas, Angelos and Kallmayer, Michael and Branzan, Daniela and Ziegler, Anette-Gabriele and J{\"u}stel, Dominik and Ntziachristos, Vasilis},
  journal={Photoacoustics},
  volume={51},
  pages={100878},
  year={2026},
  doi={10.1016/j.pacs.2026.100878}
}

@article{rietberg2025artifacts,
  title={Artifacts in photoacoustic imaging: Origins and mitigations},
  author={Rietberg, Max T. and Gr{\"o}hl, Janek and Else, Thomas R. and Bohndiek, Sarah E. and Manohar, Srirang and Cox, Benjamin T.},
  journal={Photoacoustics},
  volume={45},
  pages={100745},
  year={2025},
  doi={10.1016/j.pacs.2025.100745}
}

@article{wang2012photoacoustic,
  title   = {Photoacoustic tomography: in vivo imaging from organelles to organs},
  author  = {Wang, Lihong V. and Hu, Song},
  journal = {Science},
  volume  = {335},
  number  = {6075},
  pages   = {1458--1462},
  year    = {2012},
  doi     = {10.1126/science.1216210}
}

@article{breger2026photiqa,
  title   = {{PhotIQA}: A photoacoustic image data set with image quality ratings},
  author  = {Breger, Anna and Gr{\"o}hl, Janek and Karner, Clemens and Else, Thomas R. and Selby, Ian and Rix, Tom and Witt, Lara-Sophie and Duch{\^e}ne, Merle and Weir-McCall, Jonathan and Sch{\"o}nlieb, Carola-Bibiane},
  journal = {Sci. Data},
  volume  = {13},
  pages   = {1385},
  year    = {2026},
  doi     = {10.1038/s41597-026-07610-8}
}

@misc{breger2026photiqa_data,
  title        = {{PhotIQA}: A photoacoustic image data set with image quality ratings [dataset]},
  author       = {Breger, Anna and Gr{\"o}hl, Janek and Else, Thomas and Karner, Clemens and Rix, Tom and Witt, Lara-Sophie and Duch{\^e}ne, Merle},
  howpublished = {Zenodo, v3.0},
  year         = {2026},
  doi          = {10.5281/zenodo.13325196}
}

@misc{francis2026photoacoustic,
  title        = {Photoacoustic image quality: large-scale subjective assessment, metric comparison, and open dataset},
  author       = {Alladien, Ghanny and Francis, Kalloor Joseph and Awasthi, Navchetan},
  howpublished = {SSRN preprint},
  year         = {2026},
  doi          = {10.2139/ssrn.6332001}
}

@article{davoudi2019deep,
  title   = {Deep learning optoacoustic tomography with sparse data},
  author  = {Davoudi, Neda and De{\'a}n-Ben, Xos{\'e} Lu{\'i}s and Razansky, Daniel},
  journal = {Nat. Mach. Intell.},
  volume  = {1},
  number  = {10},
  pages   = {453--460},
  year    = {2019},
  doi     = {10.1038/s42256-019-0095-3}
}

@inproceedings{ismithdeen2025promptception,
  title={Promptception: How sensitive are large multimodal models to prompts?},
  author={Ismithdeen, Mohamed Insaf and Khattak, Muhammad Uzair and Khan, Salman},
  year={2025},
  organization={Association for Computational Linguistics}
}

@article{ozdemir2023oadat,
  title   = {{OADAT}: Experimental and synthetic clinical optoacoustic data for standardized image processing},
  author  = {Ozdemir, Firat and Lafci, Berkan and De{\'a}n-Ben, Xos{\'e} Lu{\'i}s and Razansky, Daniel and Perez-Cruz, Fernando},
  journal = {Trans. Mach. Learn. Res.},
  year    = {2023},
  url     = {https://openreview.net/forum?id=BVi6MhKO0G}
}

@article{xia2018handheld,
  title   = {Handheld real-time {LED}-based photoacoustic and ultrasound imaging system for accurate visualization of clinical metal needles and superficial vasculature to guide minimally invasive procedures},
  author  = {Xia, Wenfeng and Kuniyil Ajith Singh, Mithun and Maneas, Efthymios and Sato, Naoto and Shigeta, Yusuke and Agano, Toshitaka and Ourselin, Sebastian and West, Simeon J. and Desjardins, Adrien E.},
  journal = {Sensors},
  volume  = {18},
  number  = {5},
  pages   = {1394},
  year    = {2018},
  doi     = {10.3390/s18051394}
}

@article{grohl2025digital,
  title   = {Digital twins enable full-reference quality assessment of photoacoustic image reconstructions},
  author  = {Gr{\"o}hl, Janek and Kunyansky, Leonid and Poimala, Jenni and Else, Thomas R. and Di Cecio, Francesca and Bohndiek, Sarah E. and Cox, Ben T. and Hauptmann, Andreas},
  journal = {J. Acoust. Soc. Am.},
  volume  = {158},
  number  = {1},
  pages   = {590--601},
  year    = {2025},
  doi     = {10.1121/10.0037188}
}

@article{dispirito2021reconstructing,
  title   = {Reconstructing undersampled photoacoustic microscopy images using deep learning},
  author  = {DiSpirito, Anthony and Li, Daiwei and Vu, Tri and Chen, Maomao and Zhang, Dong and Luo, Jianwen and Horstmeyer, Roarke and Yao, Junjie},
  journal = {IEEE Trans. Med. Imaging},
  volume  = {40},
  number  = {2},
  pages   = {562--570},
  year    = {2021},
  doi     = {10.1109/TMI.2020.3031541}
}

@misc{meng2024vascular,
  title        = {Photoacoustic vascular image dataset [dataset]},
  author       = {Meng, Jing and Yu, Jialing and Liu, Chengbo},
  howpublished = {Mendeley Data, V2},
  year         = {2024},
  doi          = {10.17632/dp5jgrkd6k.2}
}

@misc{dantuma2026pam3,
  title        = {Photoacoustic and ultrasound tomography images of phantom and in-vivo data aquired with the {PAM3} scanner and corresponding visualization scripts [dataset]},
  author       = {Dantuma, Maura and Lucka, Felix and De Santi, Bruno and Bosman, Esther and Manohar, Srirang},
  howpublished = {Zenodo},
  year         = {2026},
  doi          = {10.5281/zenodo.20612980}
}

@article{kendall1938new,
  title   = {A new measure of rank correlation},
  author  = {Kendall, Maurice G.},
  journal = {Biometrika},
  volume  = {30},
  number  = {1--2},
  pages   = {81--93},
  year    = {1938},
  doi     = {10.1093/biomet/30.1-2.81}
}

@article{bradley1952rank,
  title   = {Rank analysis of incomplete block designs: {I}. {T}he method of paired comparisons},
  author  = {Bradley, Ralph Allan and Terry, Milton E.},
  journal = {Biometrika},
  volume  = {39},
  number  = {3--4},
  pages   = {324--345},
  year    = {1952},
  doi     = {10.1093/biomet/39.3-4.324}
}

@book{efron1993introduction,
  title     = {An Introduction to the Bootstrap},
  author    = {Efron, Bradley and Tibshirani, Robert J.},
  publisher = {Chapman \& Hall},
  address   = {New York},
  year      = {1993},
  doi       = {10.1007/978-1-4899-4541-9}
}

@inproceedings{hu2022lora,
  title     = {{LoRA}: Low-rank adaptation of large language models},
  author    = {Hu, Edward J. and Shen, Yelong and Wallis, Phillip and Allen-Zhu, Zeyuan and Li, Yuanzhi and Wang, Shean and Wang, Lu and Chen, Weizhu},
  booktitle = {International Conference on Learning Representations (ICLR)},
  year      = {2022},
  url       = {https://openreview.net/forum?id=nZeVKeeFYf9}
}

@inproceedings{dettmers2023qlora,
  title     = {{QLoRA}: Efficient finetuning of quantized {LLMs}},
  author    = {Dettmers, Tim and Pagnoni, Artidoro and Holtzman, Ari and Zettlemoyer, Luke},
  booktitle = {Advances in Neural Information Processing Systems 36 (NeurIPS 2023)},
  pages     = {10088--10115},
  year      = {2023},
  doi       = {10.52202/075280-0441}
}

@misc{alain2016understanding,
  title        = {Understanding intermediate layers using linear classifier probes},
  author       = {Alain, Guillaume and Bengio, Yoshua},
  howpublished = {arXiv preprint arXiv:1610.01644},
  year         = {2016},
  doi          = {10.48550/arXiv.1610.01644}
}

@article{moor2023foundation,
  title   = {Foundation models for generalist medical artificial intelligence},
  author  = {Moor, Michael and Banerjee, Oishi and Abad, Zahra Shakeri Hossein and Krumholz, Harlan M. and Leskovec, Jure and Topol, Eric J. and Rajpurkar, Pranav},
  journal = {Nature},
  volume  = {616},
  number  = {7956},
  pages   = {259--265},
  year    = {2023},
  doi     = {10.1038/s41586-023-05881-4}
}

@misc{sellergren2025medgemma,
  title        = {{MedGemma} technical report},
  author       = {Sellergren, Andrew and Kazemzadeh, Sahar and Jaroensri, Tiam and Kiraly, Atilla and others},
  howpublished = {arXiv preprint arXiv:2507.05201},
  year         = {2025},
  doi          = {10.48550/arXiv.2507.05201}
}

@inproceedings{wu2024qbench,
  title     = {{Q-Bench}: A benchmark for general-purpose foundation models on low-level vision},
  author    = {Wu, Haoning and Zhang, Zicheng and Zhang, Erli and Chen, Chaofeng and Liao, Liang and Wang, Annan and Li, Chunyi and Sun, Wenxiu and Yan, Qiong and Zhai, Guangtao and Lin, Weisi},
  booktitle = {International Conference on Learning Representations (ICLR)},
  year      = {2024},
  doi       = {10.48550/arXiv.2309.14181}
}

@inproceedings{wu2024qalign,
  title     = {{Q-Align}: Teaching {LMMs} for visual scoring via discrete text-defined levels},
  author    = {Wu, Haoning and Zhang, Zicheng and Zhang, Weixia and Chen, Chaofeng and Liao, Liang and Li, Chunyi and Gao, Yixuan and Wang, Annan and Zhang, Erli and Sun, Wenxiu and Yan, Qiong and Min, Xiongkuo and Zhai, Guangtao and Lin, Weisi},
  booktitle = {Proceedings of the 41st International Conference on Machine Learning (ICML)},
  series    = {Proc. Mach. Learn. Res.},
  volume    = {235},
  pages     = {54015--54029},
  year      = {2024},
  doi       = {10.48550/arXiv.2312.17090}
}

@article{zhu2024twoafc,
  title   = {{2AFC} prompting of large multimodal models for image quality assessment},
  author  = {Zhu, Hanwei and Sui, Xiangjie and Chen, Baoliang and Liu, Xuelin and Chen, Peilin and Fang, Yuming and Wang, Shiqi},
  journal = {IEEE Trans. Circuits Syst. Video Technol.},
  volume  = {34},
  number  = {12},
  pages   = {12873--12878},
  year    = {2024},
  doi     = {10.1109/TCSVT.2024.3434999}
}

@inproceedings{zhu2024compare2score,
  title     = {Adaptive image quality assessment via teaching large multimodal model to compare},
  author    = {Zhu, Hanwei and Wu, Haoning and Li, Yixuan and Zhang, Zicheng and Chen, Baoliang and Zhu, Lingyu and Fang, Yuming and Zhai, Guangtao and Lin, Weisi and Wang, Shiqi},
  booktitle = {Advances in Neural Information Processing Systems 37 (NeurIPS 2024)},
  pages     = {32611--32629},
  year      = {2024},
  doi       = {10.52202/079017-1024}
}

@article{park2025clinical,
  title   = {Clinical translation of photoacoustic imaging},
  author  = {Park, Jeongwoo and Choi, Seongwook and Knieling, Ferdinand and Clingman, Bryan and Bohndiek, Sarah and Wang, Lihong V. and Kim, Chulhong},
  journal = {Nature Reviews Bioengineering},
  volume  = {3},
  number  = {3},
  pages   = {193--212},
  year    = {2025},
  doi     = {10.1038/s44222-024-00240-y}
}

@article{lin2018single,
  title   = {Single-breath-hold photoacoustic computed tomography of the breast},
  author  = {Lin, Li and Hu, Peng and Shi, Junhui and Appleton, Catherine M. and Maslov, Konstantin and Li, Lei and Zhang, Ruiying and Wang, Lihong V.},
  journal = {Nature Communications},
  volume  = {9},
  number  = {1},
  pages   = {2352},
  year    = {2018},
  doi     = {10.1038/s41467-018-04576-z}
}

@article{huynh2025fast,
  title={A fast all-optical {3D} photoacoustic scanner for clinical vascular imaging},
  author={Huynh, NT and Zhang, E and Francies, O and Kuklis, F and Allen, T and Zhu, J and Abeyakoon, O and Lucka, F and Betcke, M and Jaros, J and others},
  journal={Nature Biomedical Engineering},
  volume={9},
  number={5},
  pages={638--655},
  year={2025},
  publisher={Nature Publishing Group UK, London},
  doi     = {10.1038/s41551-024-01247-x}
}

@article{li2025investigate,
  title={Investigate the Low-level Visual Perception in Vision-Language based Image Quality Assessment},
  author={Li, Yuan and Sun, Zitang and Chen, Yen-Ju and Nishida, Shin'ya},
  journal={arXiv preprint arXiv:2512.09573},
  year={2025}
}

@article{basim2026measurement,
  title={Measurement-Aware Multimodal LLM for No-Reference Low-Dose CT Quality Assessment},
  author={Basim, Kerem and Demiroglu, Tolga and Unal, Mehmet Ozan and Ertas, Metin and Yildirim, Isa},
  journal={arXiv preprint arXiv:2611.08754},
  year={2026}
}

@misc{liu2025medqbench,
  title        = {Can {MLLMs} perceive and describe medical image quality beyond scores? ({MedQ-Bench})},
  author       = {Liu, Jiyao and Wei, Jinjie and Qu, Wanying and Ma, Chenglong and Ning, Junzhi and Li, Yunheng and Chen, Ying and Zhang, Jiafan and Chen, Pengcheng and Gao, Xin and Hu, Ming and Wang, Xin and Gao, Shujian and Yang, Dingkang and Deng, Zhongying and Ye, Jin and Liu, Lihao and He, Junjun and Xu, Ningsheng},
  howpublished = {arXiv preprint arXiv:2510.01691},
  year         = {2025},
  doi          = {10.48550/arXiv.2510.01691}
}

\newpage
\appendix
\setcounter{table}{0}
\setcounter{figure}{0}
\section{Results per model and dataset}
\label{app:tables}

Table~\ref{tab:results} lists the within-object agreement of the human raters, of every model in every experiment, of the linear probe, and of the established image quality measures.

\begin{landscape}
\scriptsize
\setlength{\tabcolsep}{3pt}
\begin{longtable}{lcccccccccc}
\caption{Within-object Kendall $\tau_b$ with the human labels on the study subsets, with object-bootstrap 95\,\% CIs, per dataset and pooled. Human level: each rater against the pooled labels of the others. Image quality measures from ipasc\_iqa are oriented so that a positive $\tau_b$ means agreement with the humans. Full- and reduced-reference measures see the dataset's reference, which the models do not. $^\dagger$Labelled for this paper.}
\label{tab:results} \\
\toprule
 & PhotIQA & Davoudi et al. & OADAT & EFA & PHIRE & Digital Twin$^\dagger$ & Duke PAM$^\dagger$ & Meng et al.$^\dagger$ & PAM3$^\dagger$ & Pooled \\
\midrule
\endfirsthead
\multicolumn{11}{l}{\textit{Table \thetable, continued}} \\
\toprule
 & PhotIQA & Davoudi et al. & OADAT & EFA & PHIRE & Digital Twin$^\dagger$ & Duke PAM$^\dagger$ & Meng et al.$^\dagger$ & PAM3$^\dagger$ & Pooled \\
\midrule
\endhead
\bottomrule
\endfoot
\multicolumn{11}{l}{\textit{Human}} \\*
Human level & \shortstack{$0.74$\\[-1pt]{\tiny [0.62, 0.85]}} & \shortstack{$0.94$\\[-1pt]{\tiny [0.93, 0.96]}} & \shortstack{$0.73$\\[-1pt]{\tiny [0.70, 0.76]}} & \shortstack{$0.72$\\[-1pt]{\tiny [0.57, 0.82]}} & \shortstack{$0.45$\\[-1pt]{\tiny [0.39, 0.51]}} & \shortstack{$0.26$\\[-1pt]{\tiny [0.09, 0.42]}} & \shortstack{$0.99$\\[-1pt]{\tiny [0.97, 1.00]}} & \shortstack{$0.84$\\[-1pt]{\tiny [0.76, 0.91]}} & \shortstack{$0.28$\\[-1pt]{\tiny [-0.00, 0.54]}} & \shortstack{$0.67$\\[-1pt]{\tiny [0.60, 0.74]}} \\
\midrule
\multicolumn{11}{l}{\textit{Single image, prompt v1}} \\*
GPT-6.1 Sol & \shortstack{$0.19$\\[-1pt]{\tiny [-0.15, 0.47]}} & \shortstack{$0.52$\\[-1pt]{\tiny [0.20, 0.82]}} & \shortstack{$0.47$\\[-1pt]{\tiny [0.20, 0.67]}} & \shortstack{$0.53$\\[-1pt]{\tiny [0.24, 0.78]}} & \shortstack{$0.30$\\[-1pt]{\tiny [-0.20, 0.76]}} & \shortstack{$0.08$\\[-1pt]{\tiny [-0.14, 0.29]}} & \shortstack{$0.97$\\[-1pt]{\tiny [0.95, 0.99]}} & \shortstack{$0.22$\\[-1pt]{\tiny [0.02, 0.42]}} & \shortstack{$0.33$\\[-1pt]{\tiny [0.04, 0.61]}} & \shortstack{$0.40$\\[-1pt]{\tiny [0.30, 0.51]}} \\
Gemini 3.8 Flash & \shortstack{$0.27$\\[-1pt]{\tiny [-0.07, 0.56]}} & \shortstack{$0.91$\\[-1pt]{\tiny [0.87, 0.94]}} & \shortstack{$0.51$\\[-1pt]{\tiny [0.30, 0.74]}} & \shortstack{$-0.09$\\[-1pt]{\tiny [-0.51, 0.34]}} & \shortstack{$0.20$\\[-1pt]{\tiny [-0.43, 0.76]}} & \shortstack{$0.01$\\[-1pt]{\tiny [-0.27, 0.22]}} & \shortstack{$0.82$\\[-1pt]{\tiny [0.60, 0.97]}} & \shortstack{$0.51$\\[-1pt]{\tiny [0.29, 0.70]}} & \shortstack{$0.33$\\[-1pt]{\tiny [0.10, 0.56]}} & \shortstack{$0.40$\\[-1pt]{\tiny [0.29, 0.52]}} \\
Claude Fable 5.1 & \shortstack{$0.06$\\[-1pt]{\tiny [-0.26, 0.36]}} & \shortstack{$0.84$\\[-1pt]{\tiny [0.69, 0.96]}} & \shortstack{$-0.04$\\[-1pt]{\tiny [-0.30, 0.23]}} & \shortstack{$0.32$\\[-1pt]{\tiny [0.09, 0.52]}} & \shortstack{$0.39$\\[-1pt]{\tiny [0.07, 0.72]}} & \shortstack{$-0.02$\\[-1pt]{\tiny [-0.26, 0.23]}} & \shortstack{$0.87$\\[-1pt]{\tiny [0.70, 0.98]}} & \shortstack{$0.77$\\[-1pt]{\tiny [0.66, 0.87]}} & \shortstack{$0.24$\\[-1pt]{\tiny [-0.12, 0.58]}} & \shortstack{$0.37$\\[-1pt]{\tiny [0.25, 0.49]}} \\
GPT-6 Astra & \shortstack{$0.05$\\[-1pt]{\tiny [-0.32, 0.43]}} & \shortstack{$0.58$\\[-1pt]{\tiny [0.23, 0.87]}} & \shortstack{$0.33$\\[-1pt]{\tiny [0.06, 0.59]}} & \shortstack{$0.32$\\[-1pt]{\tiny [-0.03, 0.65]}} & \shortstack{$0.20$\\[-1pt]{\tiny [-0.20, 0.60]}} & \shortstack{$0.02$\\[-1pt]{\tiny [-0.24, 0.24]}} & \shortstack{$0.94$\\[-1pt]{\tiny [0.85, 0.99]}} & \shortstack{$0.17$\\[-1pt]{\tiny [-0.08, 0.46]}} & \shortstack{$0.44$\\[-1pt]{\tiny [0.10, 0.76]}} & \shortstack{$0.35$\\[-1pt]{\tiny [0.22, 0.47]}} \\
Gemini 4 Argon & \shortstack{$0.28$\\[-1pt]{\tiny [-0.07, 0.59]}} & \shortstack{$0.45$\\[-1pt]{\tiny [0.06, 0.80]}} & \shortstack{$0.13$\\[-1pt]{\tiny [-0.21, 0.47]}} & \shortstack{$0.15$\\[-1pt]{\tiny [-0.12, 0.44]}} & \shortstack{$0.63$\\[-1pt]{\tiny [0.27, 0.96]}} & \shortstack{$-0.06$\\[-1pt]{\tiny [-0.30, 0.21]}} & \shortstack{$0.83$\\[-1pt]{\tiny [0.63, 0.95]}} & \shortstack{$0.16$\\[-1pt]{\tiny [-0.17, 0.43]}} & \shortstack{$0.34$\\[-1pt]{\tiny [0.01, 0.66]}} & \shortstack{$0.32$\\[-1pt]{\tiny [0.19, 0.44]}} \\
Claude Haiku 5.5 & \shortstack{$-0.29$\\[-1pt]{\tiny [-0.53, -0.05]}} & \shortstack{$0.91$\\[-1pt]{\tiny [0.87, 0.95]}} & \shortstack{$0.13$\\[-1pt]{\tiny [-0.09, 0.40]}} & \shortstack{$-0.12$\\[-1pt]{\tiny [-0.45, 0.18]}} & \shortstack{$0.53$\\[-1pt]{\tiny [0.16, 0.89]}} & \shortstack{$-0.06$\\[-1pt]{\tiny [-0.21, 0.09]}} & \shortstack{$0.82$\\[-1pt]{\tiny [0.61, 0.96]}} & \shortstack{$0.38$\\[-1pt]{\tiny [0.27, 0.49]}} & \shortstack{$0.27$\\[-1pt]{\tiny [-0.06, 0.57]}} & \shortstack{$0.26$\\[-1pt]{\tiny [0.15, 0.38]}} \\
Gemma 4 E4B & \shortstack{$0.10$\\[-1pt]{\tiny [-0.17, 0.37]}} & \shortstack{$-0.07$\\[-1pt]{\tiny [-0.22, 0.07]}} & \shortstack{$0.18$\\[-1pt]{\tiny [-0.13, 0.47]}} & \shortstack{$-0.51$\\[-1pt]{\tiny [-0.72, -0.30]}} & \shortstack{$0.26$\\[-1pt]{\tiny [-0.39, 0.82]}} & \shortstack{$0.27$\\[-1pt]{\tiny [0.10, 0.43]}} & \shortstack{$0.81$\\[-1pt]{\tiny [0.71, 0.91]}} & \shortstack{$0.66$\\[-1pt]{\tiny [0.57, 0.76]}} & \shortstack{$-0.11$\\[-1pt]{\tiny [-0.38, 0.15]}} & \shortstack{$0.17$\\[-1pt]{\tiny [0.06, 0.29]}} \\
Qwen3.5 122B-A10B & \shortstack{$0.20$\\[-1pt]{\tiny [-0.22, 0.59]}} & \shortstack{$-0.17$\\[-1pt]{\tiny [-0.48, 0.18]}} & \shortstack{$-0.19$\\[-1pt]{\tiny [-0.51, 0.15]}} & \shortstack{$0.28$\\[-1pt]{\tiny [-0.14, 0.67]}} & \shortstack{$-0.10$\\[-1pt]{\tiny [-0.49, 0.20]}} & \shortstack{$0.04$\\[-1pt]{\tiny [-0.20, 0.25]}} & \shortstack{$0.80$\\[-1pt]{\tiny [0.60, 0.94]}} & \shortstack{$0.40$\\[-1pt]{\tiny [0.13, 0.67]}} & \shortstack{$0.11$\\[-1pt]{\tiny [-0.26, 0.47]}} & \shortstack{$0.17$\\[-1pt]{\tiny [0.03, 0.30]}} \\
Qwen3.5 9B & \shortstack{$0.21$\\[-1pt]{\tiny [-0.21, 0.61]}} & \shortstack{$-0.28$\\[-1pt]{\tiny [-0.59, 0.02]}} & \shortstack{$0.04$\\[-1pt]{\tiny [-0.30, 0.38]}} & \shortstack{$-0.18$\\[-1pt]{\tiny [-0.54, 0.20]}} & \shortstack{$0.20$\\[-1pt]{\tiny [0.00, 0.60]}} & \shortstack{$-0.10$\\[-1pt]{\tiny [-0.35, 0.14]}} & \shortstack{$0.70$\\[-1pt]{\tiny [0.42, 0.90]}} & \shortstack{$0.35$\\[-1pt]{\tiny [0.12, 0.56]}} & \shortstack{$0.10$\\[-1pt]{\tiny [-0.20, 0.38]}} & \shortstack{$0.13$\\[-1pt]{\tiny [-0.00, 0.25]}} \\
Qwen3.6 27B & \shortstack{$-0.20$\\[-1pt]{\tiny [-0.48, 0.10]}} & \shortstack{$-0.32$\\[-1pt]{\tiny [-0.60, -0.05]}} & \shortstack{$0.30$\\[-1pt]{\tiny [0.08, 0.50]}} & \shortstack{$0.04$\\[-1pt]{\tiny [-0.25, 0.31]}} & \shortstack{$0.20$\\[-1pt]{\tiny [-0.20, 0.60]}} & \shortstack{$0.02$\\[-1pt]{\tiny [-0.26, 0.32]}} & \shortstack{$0.82$\\[-1pt]{\tiny [0.66, 0.97]}} & \shortstack{$0.41$\\[-1pt]{\tiny [0.19, 0.59]}} & \shortstack{$-0.07$\\[-1pt]{\tiny [-0.34, 0.20]}} & \shortstack{$0.12$\\[-1pt]{\tiny [-0.00, 0.23]}} \\
MedGemma 1.5 4B & \shortstack{$0.02$\\[-1pt]{\tiny [-0.37, 0.41]}} & \shortstack{$0.02$\\[-1pt]{\tiny [-0.33, 0.37]}} & \shortstack{$0.20$\\[-1pt]{\tiny [-0.08, 0.46]}} & \shortstack{$-0.21$\\[-1pt]{\tiny [-0.33, -0.08]}} & \shortstack{$0.39$\\[-1pt]{\tiny [0.07, 0.72]}} & \shortstack{$0.37$\\[-1pt]{\tiny [0.23, 0.51]}} & \shortstack{$0.40$\\[-1pt]{\tiny [0.24, 0.57]}} & \shortstack{$-0.09$\\[-1pt]{\tiny [-0.42, 0.24]}} & \shortstack{$-0.04$\\[-1pt]{\tiny [-0.27, 0.19]}} & \shortstack{$0.10$\\[-1pt]{\tiny [-0.01, 0.20]}} \\
\midrule
\multicolumn{11}{l}{\textit{Single image, prompt v2}} \\*
Gemini 3.8 Flash & \shortstack{$0.10$\\[-1pt]{\tiny [-0.15, 0.33]}} & \shortstack{$0.94$\\[-1pt]{\tiny [0.89, 0.98]}} & \shortstack{$0.72$\\[-1pt]{\tiny [0.56, 0.86]}} & \shortstack{$0.37$\\[-1pt]{\tiny [0.07, 0.65]}} & \shortstack{$0.40$\\[-1pt]{\tiny [-0.07, 0.87]}} & \shortstack{$0.18$\\[-1pt]{\tiny [-0.03, 0.38]}} & \shortstack{$0.94$\\[-1pt]{\tiny [0.85, 1.00]}} & \shortstack{$0.80$\\[-1pt]{\tiny [0.66, 0.92]}} & \shortstack{$0.22$\\[-1pt]{\tiny [-0.09, 0.52]}} & \shortstack{$0.51$\\[-1pt]{\tiny [0.40, 0.61]}} \\
Claude Fable 5.1 & \shortstack{$0.51$\\[-1pt]{\tiny [0.35, 0.69]}} & \shortstack{$0.90$\\[-1pt]{\tiny [0.80, 0.97]}} & \shortstack{$0.57$\\[-1pt]{\tiny [0.37, 0.76]}} & \shortstack{$0.44$\\[-1pt]{\tiny [0.04, 0.81]}} & \shortstack{$0.07$\\[-1pt]{\tiny [-0.42, 0.53]}} & \shortstack{$0.14$\\[-1pt]{\tiny [-0.12, 0.32]}} & \shortstack{$0.91$\\[-1pt]{\tiny [0.83, 0.97]}} & \shortstack{$0.77$\\[-1pt]{\tiny [0.64, 0.87]}} & \shortstack{$0.02$\\[-1pt]{\tiny [-0.27, 0.33]}} & \shortstack{$0.50$\\[-1pt]{\tiny [0.38, 0.60]}} \\
GPT-6 Astra & \shortstack{$0.39$\\[-1pt]{\tiny [0.05, 0.73]}} & \shortstack{$0.43$\\[-1pt]{\tiny [0.18, 0.70]}} & \shortstack{$0.34$\\[-1pt]{\tiny [-0.04, 0.67]}} & \shortstack{$0.67$\\[-1pt]{\tiny [0.46, 0.81]}} & \shortstack{$0.24$\\[-1pt]{\tiny [-0.36, 0.73]}} & \shortstack{$0.21$\\[-1pt]{\tiny [0.05, 0.38]}} & \shortstack{$0.92$\\[-1pt]{\tiny [0.78, 1.00]}} & \shortstack{$0.57$\\[-1pt]{\tiny [0.48, 0.66]}} & \shortstack{$-0.21$\\[-1pt]{\tiny [-0.56, 0.15]}} & \shortstack{$0.39$\\[-1pt]{\tiny [0.26, 0.51]}} \\
Gemini 4 Argon & \shortstack{$0.41$\\[-1pt]{\tiny [0.07, 0.72]}} & \shortstack{$0.66$\\[-1pt]{\tiny [0.46, 0.85]}} & \shortstack{$0.52$\\[-1pt]{\tiny [0.35, 0.67]}} & \shortstack{$0.20$\\[-1pt]{\tiny [-0.12, 0.51]}} & \shortstack{$0.43$\\[-1pt]{\tiny [0.07, 0.79]}} & \shortstack{$0.20$\\[-1pt]{\tiny [-0.03, 0.45]}} & \shortstack{$0.82$\\[-1pt]{\tiny [0.71, 0.92]}} & \shortstack{$0.28$\\[-1pt]{\tiny [0.03, 0.55]}} & \shortstack{$-0.10$\\[-1pt]{\tiny [-0.48, 0.26]}} & \shortstack{$0.38$\\[-1pt]{\tiny [0.26, 0.49]}} \\
GPT-6.1 Sol & \shortstack{$0.08$\\[-1pt]{\tiny [-0.27, 0.41]}} & \shortstack{$0.41$\\[-1pt]{\tiny [0.10, 0.69]}} & \shortstack{$0.57$\\[-1pt]{\tiny [0.23, 0.84]}} & \shortstack{$0.57$\\[-1pt]{\tiny [0.30, 0.80]}} & \shortstack{$0.04$\\[-1pt]{\tiny [-0.42, 0.33]}} & \shortstack{$0.16$\\[-1pt]{\tiny [-0.04, 0.35]}} & \shortstack{$0.92$\\[-1pt]{\tiny [0.83, 0.99]}} & \shortstack{$0.52$\\[-1pt]{\tiny [0.29, 0.70]}} & \shortstack{$0.08$\\[-1pt]{\tiny [-0.33, 0.51]}} & \shortstack{$0.37$\\[-1pt]{\tiny [0.24, 0.50]}} \\
Claude Haiku 5.5 & \shortstack{$0.11$\\[-1pt]{\tiny [-0.23, 0.42]}} & \shortstack{$0.85$\\[-1pt]{\tiny [0.77, 0.92]}} & \shortstack{$0.28$\\[-1pt]{\tiny [0.09, 0.48]}} & \shortstack{$0.27$\\[-1pt]{\tiny [-0.00, 0.49]}} & \shortstack{$0.13$\\[-1pt]{\tiny [0.00, 0.27]}} & \shortstack{$0.11$\\[-1pt]{\tiny [-0.11, 0.34]}} & \shortstack{$0.80$\\[-1pt]{\tiny [0.60, 0.97]}} & \shortstack{$0.35$\\[-1pt]{\tiny [0.12, 0.58]}} & \shortstack{$0.08$\\[-1pt]{\tiny [-0.28, 0.45]}} & \shortstack{$0.33$\\[-1pt]{\tiny [0.22, 0.43]}} \\
Qwen3.6 27B & \shortstack{$-0.05$\\[-1pt]{\tiny [-0.25, 0.15]}} & \shortstack{$0.19$\\[-1pt]{\tiny [-0.03, 0.41]}} & \shortstack{$0.22$\\[-1pt]{\tiny [0.03, 0.41]}} & \shortstack{$0.26$\\[-1pt]{\tiny [0.01, 0.54]}} & \shortstack{$0.33$\\[-1pt]{\tiny [0.07, 0.67]}} & \shortstack{$-0.02$\\[-1pt]{\tiny [-0.19, 0.17]}} & \shortstack{$0.86$\\[-1pt]{\tiny [0.76, 0.96]}} & \shortstack{$0.56$\\[-1pt]{\tiny [0.37, 0.77]}} & \shortstack{$0.11$\\[-1pt]{\tiny [-0.20, 0.44]}} & \shortstack{$0.26$\\[-1pt]{\tiny [0.17, 0.36]}} \\
Qwen3.5 122B-A10B & \shortstack{$0.34$\\[-1pt]{\tiny [-0.03, 0.68]}} & \shortstack{$-0.19$\\[-1pt]{\tiny [-0.54, 0.19]}} & \shortstack{$0.06$\\[-1pt]{\tiny [-0.15, 0.26]}} & \shortstack{$0.30$\\[-1pt]{\tiny [0.01, 0.58]}} & \shortstack{$0.27$\\[-1pt]{\tiny [0.00, 0.67]}} & \shortstack{$-0.13$\\[-1pt]{\tiny [-0.44, 0.20]}} & \shortstack{$0.83$\\[-1pt]{\tiny [0.63, 0.96]}} & \shortstack{$0.55$\\[-1pt]{\tiny [0.33, 0.74]}} & \shortstack{$0.18$\\[-1pt]{\tiny [-0.12, 0.46]}} & \shortstack{$0.26$\\[-1pt]{\tiny [0.13, 0.37]}} \\
Qwen3.5 9B & \shortstack{$0.08$\\[-1pt]{\tiny [-0.24, 0.39]}} & \shortstack{$-0.04$\\[-1pt]{\tiny [-0.28, 0.24]}} & \shortstack{$0.20$\\[-1pt]{\tiny [-0.06, 0.43]}} & \shortstack{$0.40$\\[-1pt]{\tiny [0.14, 0.64]}} & \shortstack{$-0.03$\\[-1pt]{\tiny [-0.72, 0.66]}} & \shortstack{$0.04$\\[-1pt]{\tiny [-0.23, 0.30]}} & \shortstack{$0.82$\\[-1pt]{\tiny [0.60, 0.96]}} & \shortstack{$0.54$\\[-1pt]{\tiny [0.44, 0.65]}} & \shortstack{$-0.10$\\[-1pt]{\tiny [-0.43, 0.24]}} & \shortstack{$0.21$\\[-1pt]{\tiny [0.09, 0.33]}} \\
Gemma 4 E4B & \shortstack{$0.13$\\[-1pt]{\tiny [-0.15, 0.42]}} & \shortstack{$-0.27$\\[-1pt]{\tiny [-0.52, 0.04]}} & \shortstack{$0.25$\\[-1pt]{\tiny [-0.20, 0.65]}} & \shortstack{$-0.19$\\[-1pt]{\tiny [-0.64, 0.30]}} & \shortstack{$0.43$\\[-1pt]{\tiny [0.07, 0.79]}} & \shortstack{$0.09$\\[-1pt]{\tiny [-0.23, 0.37]}} & \shortstack{$0.78$\\[-1pt]{\tiny [0.62, 0.90]}} & \shortstack{$0.48$\\[-1pt]{\tiny [0.30, 0.66]}} & \shortstack{$-0.10$\\[-1pt]{\tiny [-0.33, 0.14]}} & \shortstack{$0.17$\\[-1pt]{\tiny [0.04, 0.29]}} \\
MedGemma 1.5 4B & \shortstack{$-0.17$\\[-1pt]{\tiny [-0.51, 0.18]}} & \shortstack{$-0.18$\\[-1pt]{\tiny [-0.51, 0.17]}} & \shortstack{$0.18$\\[-1pt]{\tiny [-0.21, 0.54]}} & \shortstack{$0.21$\\[-1pt]{\tiny [-0.07, 0.49]}} & \shortstack{$0.20$\\[-1pt]{\tiny [0.07, 0.33]}} & \shortstack{$0.34$\\[-1pt]{\tiny [0.09, 0.57]}} & \shortstack{$0.62$\\[-1pt]{\tiny [0.47, 0.78]}} & \shortstack{$0.28$\\[-1pt]{\tiny [0.12, 0.43]}} & \shortstack{$-0.06$\\[-1pt]{\tiny [-0.44, 0.35]}} & \shortstack{$0.13$\\[-1pt]{\tiny [0.01, 0.25]}} \\
\midrule
\multicolumn{11}{l}{\textit{Single image, fine-tuning prompt (base and fine-tuned)}} \\*
MedGemma 1.5 4B SFT & \shortstack{$0.97$\\[-1pt]{\tiny [0.93, 1.00]}} & \shortstack{$0.98$\\[-1pt]{\tiny [0.93, 1.00]}} & \shortstack{$0.87$\\[-1pt]{\tiny [0.77, 0.97]}} & \shortstack{$-0.10$\\[-1pt]{\tiny [-0.48, 0.29]}} & \shortstack{$-0.20$\\[-1pt]{\tiny [-0.33, 0.07]}} & \shortstack{$0.22$\\[-1pt]{\tiny [-0.02, 0.45]}} & \shortstack{$-0.53$\\[-1pt]{\tiny [-0.77, -0.27]}} & \shortstack{$0.20$\\[-1pt]{\tiny [-0.11, 0.53]}} & \shortstack{$0.44$\\[-1pt]{\tiny [0.17, 0.67]}} & \shortstack{$0.38$\\[-1pt]{\tiny [0.24, 0.51]}} \\
Gemma 4 E4B SFT & \shortstack{$0.92$\\[-1pt]{\tiny [0.80, 1.00]}} & \shortstack{$0.96$\\[-1pt]{\tiny [0.89, 1.00]}} & \shortstack{$0.67$\\[-1pt]{\tiny [0.47, 0.83]}} & \shortstack{$0.02$\\[-1pt]{\tiny [-0.39, 0.44]}} & \shortstack{$0.07$\\[-1pt]{\tiny [-0.33, 0.60]}} & \shortstack{$0.10$\\[-1pt]{\tiny [-0.15, 0.35]}} & \shortstack{$-0.53$\\[-1pt]{\tiny [-0.80, -0.27]}} & \shortstack{$0.07$\\[-1pt]{\tiny [-0.33, 0.49]}} & \shortstack{$0.06$\\[-1pt]{\tiny [-0.33, 0.44]}} & \shortstack{$0.29$\\[-1pt]{\tiny [0.14, 0.44]}} \\
Gemma 4 E4B & \shortstack{$0.11$\\[-1pt]{\tiny [-0.31, 0.50]}} & \shortstack{$0.09$\\[-1pt]{\tiny [-0.27, 0.42]}} & \shortstack{$-0.03$\\[-1pt]{\tiny [-0.50, 0.43]}} & \shortstack{$-0.28$\\[-1pt]{\tiny [-0.56, 0.03]}} & \shortstack{$-0.07$\\[-1pt]{\tiny [-0.33, 0.20]}} & \shortstack{$0.15$\\[-1pt]{\tiny [-0.02, 0.32]}} & \shortstack{$0.40$\\[-1pt]{\tiny [0.17, 0.60]}} & \shortstack{$0.22$\\[-1pt]{\tiny [-0.11, 0.58]}} & \shortstack{$-0.11$\\[-1pt]{\tiny [-0.44, 0.28]}} & \shortstack{$0.06$\\[-1pt]{\tiny [-0.06, 0.19]}} \\
MedGemma 1.5 4B & \shortstack{$0.19$\\[-1pt]{\tiny [-0.07, 0.47]}} & \shortstack{$-0.13$\\[-1pt]{\tiny [-0.47, 0.24]}} & \shortstack{$0.33$\\[-1pt]{\tiny [-0.00, 0.67]}} & \shortstack{$-0.22$\\[-1pt]{\tiny [-0.49, 0.09]}} & \shortstack{$-0.20$\\[-1pt]{\tiny [-0.33, 0.07]}} & \shortstack{$0.30$\\[-1pt]{\tiny [0.12, 0.50]}} & \shortstack{$-0.27$\\[-1pt]{\tiny [-0.57, 0.10]}} & \shortstack{$0.24$\\[-1pt]{\tiny [-0.02, 0.47]}} & \shortstack{$-0.00$\\[-1pt]{\tiny [-0.28, 0.28]}} & \shortstack{$0.05$\\[-1pt]{\tiny [-0.06, 0.15]}} \\
\midrule
\multicolumn{11}{l}{\textit{Forced choice (2AFC)}} \\*
Gemini 4 Argon & \shortstack{$0.75$\\[-1pt]{\tiny [0.60, 0.90]}} & \shortstack{$0.98$\\[-1pt]{\tiny [0.93, 1.00]}} & \shortstack{$0.87$\\[-1pt]{\tiny [0.76, 0.97]}} & \shortstack{$0.94$\\[-1pt]{\tiny [0.86, 0.99]}} & \shortstack{$0.16$\\[-1pt]{\tiny [-0.20, 0.53]}} & \shortstack{$0.58$\\[-1pt]{\tiny [0.42, 0.75]}} & \shortstack{$1.00$\\[-1pt]{\tiny [1.00, 1.00]}} & \shortstack{$0.93$\\[-1pt]{\tiny [0.88, 0.97]}} & \shortstack{$0.33$\\[-1pt]{\tiny [-0.06, 0.68]}} & \shortstack{$0.75$\\[-1pt]{\tiny [0.65, 0.83]}} \\
Gemini 3.8 Flash & \shortstack{$0.69$\\[-1pt]{\tiny [0.51, 0.86]}} & \shortstack{$0.94$\\[-1pt]{\tiny [0.89, 0.99]}} & \shortstack{$0.89$\\[-1pt]{\tiny [0.80, 0.97]}} & \shortstack{$0.93$\\[-1pt]{\tiny [0.84, 0.99]}} & \shortstack{$0.76$\\[-1pt]{\tiny [0.36, 1.00]}} & \shortstack{$0.48$\\[-1pt]{\tiny [0.39, 0.58]}} & \shortstack{$1.00$\\[-1pt]{\tiny [1.00, 1.00]}} & \shortstack{$0.95$\\[-1pt]{\tiny [0.90, 0.98]}} & \shortstack{$-0.02$\\[-1pt]{\tiny [-0.37, 0.30]}} & \shortstack{$0.71$\\[-1pt]{\tiny [0.61, 0.79]}} \\
GPT-6.1 Sol & \shortstack{$0.71$\\[-1pt]{\tiny [0.52, 0.88]}} & \shortstack{$0.74$\\[-1pt]{\tiny [0.60, 0.87]}} & \shortstack{$0.79$\\[-1pt]{\tiny [0.66, 0.92]}} & \shortstack{$0.85$\\[-1pt]{\tiny [0.65, 0.98]}} & \shortstack{$0.20$\\[-1pt]{\tiny [-0.07, 0.33]}} & \shortstack{$0.36$\\[-1pt]{\tiny [0.22, 0.52]}} & \shortstack{$0.97$\\[-1pt]{\tiny [0.90, 1.00]}} & \shortstack{$0.94$\\[-1pt]{\tiny [0.93, 0.95]}} & \shortstack{$0.25$\\[-1pt]{\tiny [0.07, 0.47]}} & \shortstack{$0.66$\\[-1pt]{\tiny [0.58, 0.74]}} \\
GPT-6 Astra & \shortstack{$0.68$\\[-1pt]{\tiny [0.48, 0.84]}} & \shortstack{$0.76$\\[-1pt]{\tiny [0.61, 0.90]}} & \shortstack{$0.82$\\[-1pt]{\tiny [0.69, 0.93]}} & \shortstack{$0.85$\\[-1pt]{\tiny [0.65, 0.99]}} & \shortstack{$0.07$\\[-1pt]{\tiny [-0.42, 0.53]}} & \shortstack{$0.35$\\[-1pt]{\tiny [0.23, 0.48]}} & \shortstack{$1.00$\\[-1pt]{\tiny [1.00, 1.00]}} & \shortstack{$0.90$\\[-1pt]{\tiny [0.80, 0.96]}} & \shortstack{$0.22$\\[-1pt]{\tiny [0.00, 0.45]}} & \shortstack{$0.65$\\[-1pt]{\tiny [0.56, 0.73]}} \\
Claude Fable 5.1 & \shortstack{$0.73$\\[-1pt]{\tiny [0.56, 0.88]}} & \shortstack{$0.99$\\[-1pt]{\tiny [0.97, 1.00]}} & \shortstack{$0.74$\\[-1pt]{\tiny [0.58, 0.88]}} & \shortstack{$0.65$\\[-1pt]{\tiny [0.50, 0.80]}} & \shortstack{$0.10$\\[-1pt]{\tiny [-0.47, 0.56]}} & \shortstack{$-0.02$\\[-1pt]{\tiny [-0.23, 0.18]}} & \shortstack{$0.97$\\[-1pt]{\tiny [0.90, 1.00]}} & \shortstack{$0.86$\\[-1pt]{\tiny [0.77, 0.93]}} & \shortstack{$0.33$\\[-1pt]{\tiny [-0.03, 0.67]}} & \shortstack{$0.63$\\[-1pt]{\tiny [0.53, 0.72]}} \\
Claude Haiku 5.5 & \shortstack{$0.63$\\[-1pt]{\tiny [0.44, 0.82]}} & \shortstack{$0.85$\\[-1pt]{\tiny [0.79, 0.91]}} & \shortstack{$0.66$\\[-1pt]{\tiny [0.51, 0.80]}} & \shortstack{$0.53$\\[-1pt]{\tiny [0.14, 0.83]}} & \shortstack{$0.39$\\[-1pt]{\tiny [0.03, 0.72]}} & \shortstack{$0.33$\\[-1pt]{\tiny [0.17, 0.48]}} & \shortstack{$0.87$\\[-1pt]{\tiny [0.68, 0.98]}} & \shortstack{$0.74$\\[-1pt]{\tiny [0.66, 0.83]}} & \shortstack{$0.25$\\[-1pt]{\tiny [-0.07, 0.57]}} & \shortstack{$0.59$\\[-1pt]{\tiny [0.50, 0.67]}} \\
Qwen3.5 122B-A10B & \shortstack{$0.51$\\[-1pt]{\tiny [0.32, 0.71]}} & \shortstack{$0.47$\\[-1pt]{\tiny [0.17, 0.68]}} & \shortstack{$0.64$\\[-1pt]{\tiny [0.42, 0.83]}} & \shortstack{$0.84$\\[-1pt]{\tiny [0.74, 0.93]}} & \shortstack{$0.33$\\[-1pt]{\tiny [-0.07, 0.73]}} & \shortstack{$0.34$\\[-1pt]{\tiny [0.18, 0.49]}} & \shortstack{$0.91$\\[-1pt]{\tiny [0.82, 0.98]}} & \shortstack{$0.92$\\[-1pt]{\tiny [0.87, 0.95]}} & \shortstack{$0.11$\\[-1pt]{\tiny [-0.22, 0.43]}} & \shortstack{$0.56$\\[-1pt]{\tiny [0.47, 0.65]}} \\
Qwen3.6 27B & \shortstack{$0.48$\\[-1pt]{\tiny [0.28, 0.67]}} & \shortstack{$0.38$\\[-1pt]{\tiny [0.17, 0.61]}} & \shortstack{$0.65$\\[-1pt]{\tiny [0.42, 0.82]}} & \shortstack{$0.74$\\[-1pt]{\tiny [0.56, 0.88]}} & \shortstack{$0.50$\\[-1pt]{\tiny [0.20, 0.79]}} & \shortstack{$0.46$\\[-1pt]{\tiny [0.27, 0.63]}} & \shortstack{$0.95$\\[-1pt]{\tiny [0.90, 0.99]}} & \shortstack{$0.73$\\[-1pt]{\tiny [0.58, 0.86]}} & \shortstack{$0.12$\\[-1pt]{\tiny [-0.17, 0.41]}} & \shortstack{$0.54$\\[-1pt]{\tiny [0.46, 0.63]}} \\
Qwen3.5 9B & \shortstack{$0.29$\\[-1pt]{\tiny [0.06, 0.53]}} & \shortstack{$0.44$\\[-1pt]{\tiny [0.23, 0.64]}} & \shortstack{$0.16$\\[-1pt]{\tiny [-0.15, 0.44]}} & \shortstack{$0.46$\\[-1pt]{\tiny [0.18, 0.69]}} & \shortstack{$-0.04$\\[-1pt]{\tiny [-0.33, 0.42]}} & \shortstack{$0.07$\\[-1pt]{\tiny [-0.16, 0.28]}} & \shortstack{$0.79$\\[-1pt]{\tiny [0.58, 0.94]}} & \shortstack{$0.63$\\[-1pt]{\tiny [0.42, 0.79]}} & \shortstack{$0.07$\\[-1pt]{\tiny [-0.23, 0.39]}} & \shortstack{$0.33$\\[-1pt]{\tiny [0.23, 0.43]}} \\
Gemma 4 E4B (P(A)) & \shortstack{$0.19$\\[-1pt]{\tiny [-0.05, 0.42]}} & \shortstack{$-0.04$\\[-1pt]{\tiny [-0.24, 0.16]}} & \shortstack{$-0.07$\\[-1pt]{\tiny [-0.37, 0.20]}} & \shortstack{$0.14$\\[-1pt]{\tiny [-0.17, 0.43]}} & \shortstack{$0.07$\\[-1pt]{\tiny [-0.20, 0.33]}} & \shortstack{$0.03$\\[-1pt]{\tiny [-0.18, 0.27]}} & \shortstack{$0.50$\\[-1pt]{\tiny [0.33, 0.67]}} & \shortstack{$0.67$\\[-1pt]{\tiny [0.44, 0.87]}} & \shortstack{$0.28$\\[-1pt]{\tiny [-0.00, 0.56]}} & \shortstack{$0.21$\\[-1pt]{\tiny [0.11, 0.30]}} \\
Gemma 4 E4B & \shortstack{$0.16$\\[-1pt]{\tiny [-0.08, 0.42]}} & \shortstack{$-0.16$\\[-1pt]{\tiny [-0.43, 0.10]}} & \shortstack{$-0.16$\\[-1pt]{\tiny [-0.44, 0.04]}} & \shortstack{$0.17$\\[-1pt]{\tiny [0.00, 0.35]}} & \shortstack{$0.16$\\[-1pt]{\tiny [-0.13, 0.49]}} & \shortstack{$0.09$\\[-1pt]{\tiny [-0.18, 0.37]}} & \shortstack{$0.38$\\[-1pt]{\tiny [0.19, 0.56]}} & \shortstack{$0.26$\\[-1pt]{\tiny [0.05, 0.53]}} & \shortstack{$-0.07$\\[-1pt]{\tiny [-0.27, 0.14]}} & \shortstack{$0.09$\\[-1pt]{\tiny [-0.00, 0.18]}} \\
MedGemma 1.5 4B (P(A)) & \shortstack{$-0.29$\\[-1pt]{\tiny [-0.52, -0.05]}} & \shortstack{$-0.02$\\[-1pt]{\tiny [-0.33, 0.31]}} & \shortstack{$0.20$\\[-1pt]{\tiny [-0.13, 0.53]}} & \shortstack{$0.31$\\[-1pt]{\tiny [0.05, 0.54]}} & \shortstack{$0.20$\\[-1pt]{\tiny [-0.20, 0.60]}} & \shortstack{$0.23$\\[-1pt]{\tiny [-0.00, 0.45]}} & \shortstack{$0.37$\\[-1pt]{\tiny [0.07, 0.63]}} & \shortstack{$-0.40$\\[-1pt]{\tiny [-0.64, -0.13]}} & \shortstack{$0.00$\\[-1pt]{\tiny [-0.33, 0.39]}} & \shortstack{$0.04$\\[-1pt]{\tiny [-0.08, 0.15]}} \\
MedGemma 1.5 4B & \shortstack{$-0.09$\\[-1pt]{\tiny [-0.33, 0.13]}} & \shortstack{$-0.00$\\[-1pt]{\tiny [-0.22, 0.25]}} & \shortstack{$0.08$\\[-1pt]{\tiny [-0.19, 0.35]}} & \shortstack{$0.22$\\[-1pt]{\tiny [0.04, 0.45]}} & \shortstack{$0.00$\\[-1pt]{\tiny [0.00, 0.00]}} & \shortstack{$0.17$\\[-1pt]{\tiny [-0.06, 0.40]}} & \shortstack{$0.04$\\[-1pt]{\tiny [-0.13, 0.20]}} & \shortstack{$-0.42$\\[-1pt]{\tiny [-0.66, -0.19]}} & \shortstack{$0.00$\\[-1pt]{\tiny [0.00, 0.00]}} & \shortstack{$-0.01$\\[-1pt]{\tiny [-0.09, 0.07]}} \\
\midrule
\multicolumn{11}{l}{\textit{Linear probe on the vision features (in distribution)}} \\*
Gemma 4 E4B & \shortstack{$0.92$\\[-1pt]{\tiny [0.82, 1.00]}} & \shortstack{$1.00$\\[-1pt]{\tiny [1.00, 1.00]}} & \shortstack{$0.90$\\[-1pt]{\tiny [0.80, 0.97]}} & \shortstack{$0.72$\\[-1pt]{\tiny [0.47, 0.93]}} & \shortstack{$0.07$\\[-1pt]{\tiny [-0.20, 0.33]}} & \shortstack{$0.43$\\[-1pt]{\tiny [0.35, 0.50]}} & \shortstack{$1.00$\\[-1pt]{\tiny [1.00, 1.00]}} & \shortstack{$0.96$\\[-1pt]{\tiny [0.89, 1.00]}} & \shortstack{$0.67$\\[-1pt]{\tiny [0.33, 0.94]}} & -- \\
MedGemma 1.5 4B & \shortstack{$0.87$\\[-1pt]{\tiny [0.73, 0.99]}} & \shortstack{$1.00$\\[-1pt]{\tiny [1.00, 1.00]}} & \shortstack{$0.90$\\[-1pt]{\tiny [0.80, 1.00]}} & \shortstack{$0.77$\\[-1pt]{\tiny [0.52, 0.97]}} & \shortstack{$0.60$\\[-1pt]{\tiny [0.33, 0.87]}} & \shortstack{$0.45$\\[-1pt]{\tiny [0.40, 0.50]}} & \shortstack{$1.00$\\[-1pt]{\tiny [1.00, 1.00]}} & \shortstack{$0.98$\\[-1pt]{\tiny [0.93, 1.00]}} & \shortstack{$0.44$\\[-1pt]{\tiny [0.17, 0.72]}} & -- \\
\multicolumn{11}{l}{\textit{Linear probe on the vision features (held-out datasets)}} \\*
Gemma 4 E4B & \shortstack{$-0.04$\\[-1pt]{\tiny [-0.28, 0.21]}} & \shortstack{$0.53$\\[-1pt]{\tiny [0.07, 1.00]}} & \shortstack{$-0.40$\\[-1pt]{\tiny [-0.53, -0.27]}} & \shortstack{$0.62$\\[-1pt]{\tiny [0.35, 0.82]}} & \shortstack{$0.07$\\[-1pt]{\tiny [-0.20, 0.33]}} & \shortstack{$0.17$\\[-1pt]{\tiny [-0.05, 0.40]}} & \shortstack{$0.77$\\[-1pt]{\tiny [0.67, 0.87]}} & \shortstack{$-0.16$\\[-1pt]{\tiny [-0.44, 0.13]}} & \shortstack{$0.11$\\[-1pt]{\tiny [-0.22, 0.44]}} & -- \\
MedGemma 1.5 4B & \shortstack{$-0.61$\\[-1pt]{\tiny [-0.89, -0.24]}} & \shortstack{$0.51$\\[-1pt]{\tiny [0.38, 0.64]}} & \shortstack{$0.63$\\[-1pt]{\tiny [0.43, 0.83]}} & \shortstack{$0.83$\\[-1pt]{\tiny [0.68, 0.96]}} & \shortstack{$0.20$\\[-1pt]{\tiny [-0.20, 0.60]}} & \shortstack{$0.03$\\[-1pt]{\tiny [-0.08, 0.15]}} & \shortstack{$0.07$\\[-1pt]{\tiny [-0.23, 0.37]}} & \shortstack{$0.71$\\[-1pt]{\tiny [0.53, 0.89]}} & \shortstack{$0.17$\\[-1pt]{\tiny [-0.17, 0.44]}} & -- \\
\midrule
\multicolumn{11}{l}{\textit{Image quality measures, full reference}} \\*
DISTS & \shortstack{$0.77$\\[-1pt]{\tiny [0.60, 0.92]}} & \shortstack{$0.98$\\[-1pt]{\tiny [0.93, 1.00]}} & \shortstack{$0.93$\\[-1pt]{\tiny [0.83, 1.00]}} & \shortstack{$0.77$\\[-1pt]{\tiny [0.52, 0.95]}} & \shortstack{$0.73$\\[-1pt]{\tiny [0.20, 1.00]}} & \shortstack{$0.53$\\[-1pt]{\tiny [0.40, 0.67]}} & \shortstack{$1.00$\\[-1pt]{\tiny [1.00, 1.00]}} & \shortstack{$0.98$\\[-1pt]{\tiny [0.93, 1.00]}} & \shortstack{$0.61$\\[-1pt]{\tiny [0.33, 0.83]}} & \shortstack{$0.81$\\[-1pt]{\tiny [0.75, 0.88]}} \\
LPIPS & \shortstack{$0.82$\\[-1pt]{\tiny [0.66, 0.96]}} & \shortstack{$1.00$\\[-1pt]{\tiny [1.00, 1.00]}} & \shortstack{$0.83$\\[-1pt]{\tiny [0.73, 0.93]}} & \shortstack{$0.77$\\[-1pt]{\tiny [0.52, 0.95]}} & \shortstack{$0.60$\\[-1pt]{\tiny [0.33, 0.87]}} & \shortstack{$0.50$\\[-1pt]{\tiny [0.37, 0.63]}} & \shortstack{$1.00$\\[-1pt]{\tiny [1.00, 1.00]}} & \shortstack{$0.98$\\[-1pt]{\tiny [0.93, 1.00]}} & \shortstack{$0.61$\\[-1pt]{\tiny [0.33, 0.83]}} & \shortstack{$0.80$\\[-1pt]{\tiny [0.73, 0.86]}} \\
HAARPSI & \shortstack{$0.82$\\[-1pt]{\tiny [0.66, 0.96]}} & \shortstack{$1.00$\\[-1pt]{\tiny [1.00, 1.00]}} & \shortstack{$0.63$\\[-1pt]{\tiny [0.43, 0.83]}} & \shortstack{$0.75$\\[-1pt]{\tiny [0.50, 0.95]}} & \shortstack{$0.60$\\[-1pt]{\tiny [0.07, 1.00]}} & \shortstack{$0.47$\\[-1pt]{\tiny [0.33, 0.60]}} & \shortstack{$1.00$\\[-1pt]{\tiny [1.00, 1.00]}} & \shortstack{$0.98$\\[-1pt]{\tiny [0.93, 1.00]}} & \shortstack{$0.61$\\[-1pt]{\tiny [0.33, 0.83]}} & \shortstack{$0.77$\\[-1pt]{\tiny [0.70, 0.84]}} \\
MSSSIM & \shortstack{$0.82$\\[-1pt]{\tiny [0.67, 0.95]}} & \shortstack{$0.98$\\[-1pt]{\tiny [0.93, 1.00]}} & \shortstack{$0.60$\\[-1pt]{\tiny [0.47, 0.77]}} & \shortstack{$0.83$\\[-1pt]{\tiny [0.67, 0.96]}} & \shortstack{$0.60$\\[-1pt]{\tiny [0.07, 1.00]}} & \shortstack{$0.47$\\[-1pt]{\tiny [0.32, 0.60]}} & \shortstack{$0.97$\\[-1pt]{\tiny [0.90, 1.00]}} & \shortstack{$0.98$\\[-1pt]{\tiny [0.93, 1.00]}} & \shortstack{$0.61$\\[-1pt]{\tiny [0.33, 0.83]}} & \shortstack{$0.77$\\[-1pt]{\tiny [0.70, 0.84]}} \\
MSGMSD & \shortstack{$0.72$\\[-1pt]{\tiny [0.54, 0.87]}} & \shortstack{$1.00$\\[-1pt]{\tiny [1.00, 1.00]}} & \shortstack{$0.60$\\[-1pt]{\tiny [0.43, 0.80]}} & \shortstack{$0.79$\\[-1pt]{\tiny [0.56, 0.97]}} & \shortstack{$0.73$\\[-1pt]{\tiny [0.20, 1.00]}} & \shortstack{$0.50$\\[-1pt]{\tiny [0.37, 0.62]}} & \shortstack{$1.00$\\[-1pt]{\tiny [1.00, 1.00]}} & \shortstack{$0.98$\\[-1pt]{\tiny [0.93, 1.00]}} & \shortstack{$0.61$\\[-1pt]{\tiny [0.33, 0.83]}} & \shortstack{$0.77$\\[-1pt]{\tiny [0.70, 0.84]}} \\
HAARPSImed & \shortstack{$0.82$\\[-1pt]{\tiny [0.66, 0.96]}} & \shortstack{$1.00$\\[-1pt]{\tiny [1.00, 1.00]}} & \shortstack{$0.60$\\[-1pt]{\tiny [0.43, 0.80]}} & \shortstack{$0.75$\\[-1pt]{\tiny [0.50, 0.95]}} & \shortstack{$0.60$\\[-1pt]{\tiny [0.07, 1.00]}} & \shortstack{$0.45$\\[-1pt]{\tiny [0.32, 0.57]}} & \shortstack{$1.00$\\[-1pt]{\tiny [1.00, 1.00]}} & \shortstack{$0.98$\\[-1pt]{\tiny [0.93, 1.00]}} & \shortstack{$0.61$\\[-1pt]{\tiny [0.33, 0.83]}} & \shortstack{$0.77$\\[-1pt]{\tiny [0.69, 0.84]}} \\
IWSSIM & \shortstack{$0.72$\\[-1pt]{\tiny [0.54, 0.87]}} & \shortstack{$1.00$\\[-1pt]{\tiny [1.00, 1.00]}} & \shortstack{$0.57$\\[-1pt]{\tiny [0.27, 0.80]}} & \shortstack{$0.83$\\[-1pt]{\tiny [0.67, 0.96]}} & \shortstack{$0.73$\\[-1pt]{\tiny [0.20, 1.00]}} & \shortstack{$0.43$\\[-1pt]{\tiny [0.32, 0.55]}} & \shortstack{$1.00$\\[-1pt]{\tiny [1.00, 1.00]}} & \shortstack{$0.98$\\[-1pt]{\tiny [0.93, 1.00]}} & \shortstack{$0.61$\\[-1pt]{\tiny [0.33, 0.83]}} & \shortstack{$0.76$\\[-1pt]{\tiny [0.68, 0.83]}} \\
S3IM & \shortstack{$0.87$\\[-1pt]{\tiny [0.73, 0.99]}} & \shortstack{$0.98$\\[-1pt]{\tiny [0.93, 1.00]}} & \shortstack{$0.47$\\[-1pt]{\tiny [0.23, 0.70]}} & \shortstack{$0.83$\\[-1pt]{\tiny [0.67, 0.96]}} & \shortstack{$0.73$\\[-1pt]{\tiny [0.20, 1.00]}} & \shortstack{$0.38$\\[-1pt]{\tiny [0.23, 0.53]}} & \shortstack{$0.93$\\[-1pt]{\tiny [0.83, 1.00]}} & \shortstack{$0.98$\\[-1pt]{\tiny [0.93, 1.00]}} & \shortstack{$0.61$\\[-1pt]{\tiny [0.33, 0.83]}} & \shortstack{$0.76$\\[-1pt]{\tiny [0.68, 0.83]}} \\
FSIM & \shortstack{$0.77$\\[-1pt]{\tiny [0.61, 0.92]}} & \shortstack{$1.00$\\[-1pt]{\tiny [1.00, 1.00]}} & \shortstack{$0.57$\\[-1pt]{\tiny [0.40, 0.73]}} & \shortstack{$0.72$\\[-1pt]{\tiny [0.45, 0.95]}} & \shortstack{$0.73$\\[-1pt]{\tiny [0.20, 1.00]}} & \shortstack{$0.33$\\[-1pt]{\tiny [0.18, 0.48]}} & \shortstack{$0.97$\\[-1pt]{\tiny [0.90, 1.00]}} & \shortstack{$0.98$\\[-1pt]{\tiny [0.93, 1.00]}} & \shortstack{$0.61$\\[-1pt]{\tiny [0.33, 0.83]}} & \shortstack{$0.74$\\[-1pt]{\tiny [0.67, 0.82]}} \\
GMSD & \shortstack{$0.65$\\[-1pt]{\tiny [0.46, 0.85]}} & \shortstack{$1.00$\\[-1pt]{\tiny [1.00, 1.00]}} & \shortstack{$0.63$\\[-1pt]{\tiny [0.43, 0.83]}} & \shortstack{$0.72$\\[-1pt]{\tiny [0.45, 0.92]}} & \shortstack{$0.73$\\[-1pt]{\tiny [0.20, 1.00]}} & \shortstack{$0.43$\\[-1pt]{\tiny [0.27, 0.58]}} & \shortstack{$0.97$\\[-1pt]{\tiny [0.90, 1.00]}} & \shortstack{$0.98$\\[-1pt]{\tiny [0.93, 1.00]}} & \shortstack{$0.61$\\[-1pt]{\tiny [0.33, 0.83]}} & \shortstack{$0.74$\\[-1pt]{\tiny [0.67, 0.82]}} \\
SSIM & \shortstack{$0.82$\\[-1pt]{\tiny [0.66, 0.96]}} & \shortstack{$0.98$\\[-1pt]{\tiny [0.93, 1.00]}} & \shortstack{$0.47$\\[-1pt]{\tiny [0.23, 0.70]}} & \shortstack{$0.83$\\[-1pt]{\tiny [0.67, 0.96]}} & \shortstack{$0.47$\\[-1pt]{\tiny [0.07, 0.87]}} & \shortstack{$0.35$\\[-1pt]{\tiny [0.17, 0.53]}} & \shortstack{$0.97$\\[-1pt]{\tiny [0.90, 1.00]}} & \shortstack{$0.98$\\[-1pt]{\tiny [0.93, 1.00]}} & \shortstack{$0.61$\\[-1pt]{\tiny [0.33, 0.83]}} & \shortstack{$0.73$\\[-1pt]{\tiny [0.66, 0.81]}} \\
MAE & \shortstack{$0.70$\\[-1pt]{\tiny [0.51, 0.88]}} & \shortstack{$0.91$\\[-1pt]{\tiny [0.82, 1.00]}} & \shortstack{$0.67$\\[-1pt]{\tiny [0.47, 0.87]}} & \shortstack{$0.83$\\[-1pt]{\tiny [0.67, 0.96]}} & \shortstack{$0.33$\\[-1pt]{\tiny [-0.07, 0.73]}} & \shortstack{$0.38$\\[-1pt]{\tiny [0.15, 0.60]}} & \shortstack{$0.97$\\[-1pt]{\tiny [0.90, 1.00]}} & \shortstack{$0.98$\\[-1pt]{\tiny [0.93, 1.00]}} & \shortstack{$0.61$\\[-1pt]{\tiny [0.33, 0.83]}} & \shortstack{$0.73$\\[-1pt]{\tiny [0.65, 0.80]}} \\
MSE & \shortstack{$0.65$\\[-1pt]{\tiny [0.41, 0.87]}} & \shortstack{$0.91$\\[-1pt]{\tiny [0.82, 1.00]}} & \shortstack{$0.73$\\[-1pt]{\tiny [0.53, 0.90]}} & \shortstack{$0.83$\\[-1pt]{\tiny [0.67, 0.96]}} & \shortstack{$0.33$\\[-1pt]{\tiny [-0.07, 0.73]}} & \shortstack{$0.47$\\[-1pt]{\tiny [0.27, 0.65]}} & \shortstack{$0.93$\\[-1pt]{\tiny [0.83, 1.00]}} & \shortstack{$0.98$\\[-1pt]{\tiny [0.93, 1.00]}} & \shortstack{$0.56$\\[-1pt]{\tiny [0.28, 0.83]}} & \shortstack{$0.72$\\[-1pt]{\tiny [0.64, 0.80]}} \\
PSNR & \shortstack{$0.65$\\[-1pt]{\tiny [0.41, 0.87]}} & \shortstack{$0.91$\\[-1pt]{\tiny [0.82, 1.00]}} & \shortstack{$0.73$\\[-1pt]{\tiny [0.53, 0.90]}} & \shortstack{$0.83$\\[-1pt]{\tiny [0.67, 0.96]}} & \shortstack{$0.33$\\[-1pt]{\tiny [-0.07, 0.73]}} & \shortstack{$0.47$\\[-1pt]{\tiny [0.27, 0.65]}} & \shortstack{$0.93$\\[-1pt]{\tiny [0.83, 1.00]}} & \shortstack{$0.98$\\[-1pt]{\tiny [0.93, 1.00]}} & \shortstack{$0.56$\\[-1pt]{\tiny [0.28, 0.83]}} & \shortstack{$0.72$\\[-1pt]{\tiny [0.64, 0.80]}} \\
VIF & \shortstack{$0.45$\\[-1pt]{\tiny [0.21, 0.69]}} & \shortstack{$1.00$\\[-1pt]{\tiny [1.00, 1.00]}} & \shortstack{$0.70$\\[-1pt]{\tiny [0.53, 0.87]}} & \shortstack{$0.85$\\[-1pt]{\tiny [0.55, 1.00]}} & \shortstack{$0.33$\\[-1pt]{\tiny [-0.07, 0.73]}} & \shortstack{$0.35$\\[-1pt]{\tiny [0.20, 0.53]}} & \shortstack{$1.00$\\[-1pt]{\tiny [1.00, 1.00]}} & \shortstack{$0.98$\\[-1pt]{\tiny [0.93, 1.00]}} & \shortstack{$0.61$\\[-1pt]{\tiny [0.33, 0.83]}} & \shortstack{$0.70$\\[-1pt]{\tiny [0.62, 0.79]}} \\
\midrule
\multicolumn{11}{l}{\textit{Image quality measures, reduced reference}} \\*
CNR & \shortstack{$0.66$\\[-1pt]{\tiny [0.50, 0.84]}} & -- & -- & -- & -- & -- & \shortstack{$1.00$\\[-1pt]{\tiny [1.00, 1.00]}} & \shortstack{$0.96$\\[-1pt]{\tiny [0.88, 1.00]}} & -- & \shortstack{$0.84$\\[-1pt]{\tiny [0.74, 0.93]}} \\
SNR & \shortstack{$0.66$\\[-1pt]{\tiny [0.50, 0.84]}} & -- & -- & -- & -- & -- & \shortstack{$0.97$\\[-1pt]{\tiny [0.90, 1.00]}} & \shortstack{$0.92$\\[-1pt]{\tiny [0.84, 1.00]}} & -- & \shortstack{$0.82$\\[-1pt]{\tiny [0.72, 0.91]}} \\
\midrule
\multicolumn{11}{l}{\textit{Image quality measures, no reference}} \\*
TV & \shortstack{$0.77$\\[-1pt]{\tiny [0.61, 0.92]}} & \shortstack{$0.96$\\[-1pt]{\tiny [0.89, 1.00]}} & \shortstack{$0.40$\\[-1pt]{\tiny [0.13, 0.67]}} & \shortstack{$0.72$\\[-1pt]{\tiny [0.45, 0.95]}} & \shortstack{$-0.07$\\[-1pt]{\tiny [-0.33, 0.20]}} & \shortstack{$-0.42$\\[-1pt]{\tiny [-0.52, -0.32]}} & \shortstack{$-1.00$\\[-1pt]{\tiny [-1.00, -1.00]}} & \shortstack{$0.98$\\[-1pt]{\tiny [0.93, 1.00]}} & \shortstack{$-0.50$\\[-1pt]{\tiny [-0.72, -0.28]}} & \shortstack{$0.21$\\[-1pt]{\tiny [0.05, 0.37]}} \\
BRISQUE & \shortstack{$-0.55$\\[-1pt]{\tiny [-0.74, -0.36]}} & \shortstack{$0.87$\\[-1pt]{\tiny [0.67, 1.00]}} & \shortstack{$-0.13$\\[-1pt]{\tiny [-0.40, 0.13]}} & \shortstack{$-0.40$\\[-1pt]{\tiny [-0.67, -0.11]}} & \shortstack{$0.47$\\[-1pt]{\tiny [0.07, 0.87]}} & \shortstack{$0.47$\\[-1pt]{\tiny [0.28, 0.65]}} & \shortstack{$0.63$\\[-1pt]{\tiny [0.53, 0.73]}} & \shortstack{$0.51$\\[-1pt]{\tiny [0.44, 0.58]}} & \shortstack{$0.17$\\[-1pt]{\tiny [-0.17, 0.50]}} & \shortstack{$0.18$\\[-1pt]{\tiny [0.05, 0.31]}} \\
CLIPIQA & \shortstack{$-0.09$\\[-1pt]{\tiny [-0.39, 0.26]}} & \shortstack{$-0.04$\\[-1pt]{\tiny [-0.38, 0.24]}} & \shortstack{$-0.30$\\[-1pt]{\tiny [-0.60, -0.03]}} & \shortstack{$0.07$\\[-1pt]{\tiny [-0.28, 0.40]}} & \shortstack{$-0.20$\\[-1pt]{\tiny [-0.73, 0.47]}} & \shortstack{$0.38$\\[-1pt]{\tiny [0.23, 0.57]}} & \shortstack{$0.37$\\[-1pt]{\tiny [0.07, 0.70]}} & \shortstack{$-0.11$\\[-1pt]{\tiny [-0.31, 0.11]}} & \shortstack{$0.11$\\[-1pt]{\tiny [-0.06, 0.28]}} & \shortstack{$0.02$\\[-1pt]{\tiny [-0.09, 0.12]}} \\
\end{longtable}
\end{landscape}

\section{Further methods}
\label{app:methods}

The subsets, prompts, inference settings and primary outcome (Section~\ref{sec:metrics}) were fixed before any model was run, and the difficulty tiers (Section~\ref{sec:tiers}) before any result was analysed. The 2AFC experiment (commit \texttt{e567ef7}), the linear probe and the fine-tuning (\texttt{37ed15f}) were added after the single-image results had been seen.

\paragraph{Bradley--Terry fit}
The probability that variant $i$ is preferred over variant $j$ is $\sigma(\beta_i - \beta_j)$, with
the logistic function $\sigma$ and strengths $\beta$, estimated as the maximum a posteriori under a
Gaussian prior with standard deviation 3 by Newton's method per object and anchored at the
reference ($\beta_\text{ref} = 0$), following \texttt{ipasc\_iqa}.

\paragraph{In-house annotation}
For each object, the annotation interface inserts the variants and the reference one at a time
into a ranked list by binary search, asking at each step which of two images is better. The three
raters annotated independently and made 312, 307 and 315 comparisons: 103, 99 and 97 on Digital
Twin, 66, 69 and 74 on Duke PAM, 89, 83 and 88 on Meng et al., and 54, 56 and 56 on PAM3.

\paragraph{Model hosting}
The four smaller open models ran from 4-bit GGUF weights on an LM Studio server with an NVIDIA RTX
5060 Ti 16\,GB GPU, one model at a time. Qwen3.5 122B-A10B ran from a Q4\_K\_M quantisation on an
NVIDIA RTX Pro 6000 Blackwell 96\,GB GPU. In 2AFC, MedGemma 1.5 4B and Gemma 4 E4B ran in bfloat16 with Hugging Face Transformers and reasoning off on the RTX Pro 6000, to read their next-token probabilities. The Qwen models ran on LM Studio with the same weights as for single images.

\paragraph{Parsing, retries and repeats}
Answers were parsed leniently (code fences, unquoted keys, surrounding text). An empty, unparseable
or incomplete answer was retried up to three times (five for Qwen3.5 122B-A10B and in 2AFC) with a
new sampling seed, and the first valid answer was used. For the five models with three repeats, using
a single repeat instead of the median changed the pooled within-object $\tb$ by at most 0.06 for the
two proprietary and 0.10 for the three open models (agreement between repeats in Section~\ref{sec:results}).

\paragraph{Linear probe}
Only the vision encoder and the projection of the Hugging Face checkpoints were loaded, in bfloat16.
The image tokens were mean-pooled with padding excluded, the features standardised, and the ridge
penalty chosen from 15 log-spaced values between $10^{-2}$ and $10^{5}$ by internal
cross-validation.

\paragraph{Fine-tuning}
LoRA adapters with rank $r = 16$, scaling $\alpha = 32$ and dropout 0.05 were trained on the query,
key, value, output and feed-forward projections of the language model, with the base weights in
4-bit NF4 with double quantisation and bfloat16 computation. Training ran for three epochs with
batch size 1 and gradient accumulation 4 (about 290 optimiser steps per epoch), a learning rate of
$10^{-4}$ with 5\% linear warm-up and one cosine decay over all epochs, and seed 0, with the dataset
weights of Table~\ref{tab:split}. In a preliminary run with plain cross-entropy on a JSON answer,
the models collapsed onto a few values, which motivated the single-digit answer and the soft target.

\begin{table}[h]
\centering
\footnotesize
\caption{Fine-tuning data. Training images are the labelled images outside the study subsets, and their
loss weights give each dataset the same total weight.}
\label{tab:split}
\begin{tabular}{@{}lrrr@{}}
\toprule
Dataset & Training images & Training objects & Loss weight \\
\midrule
PhotIQA & 1,095 & 365 & 0.35 \\
Davoudi et al. & 30 & 6 & 12.9 \\
OADAT & 40 & 10 & 9.7 \\
\midrule
Total & 1,165 & 381 & \\
\bottomrule
\end{tabular}
\end{table}

\paragraph{Software}
The experiments were implemented in Python with \texttt{ipasc\_iqa} for data handling, SciPy for
the correlations, scikit-learn for the probe, and PyTorch, Hugging Face Transformers and PEFT for
the fine-tuning. Every model call was logged with the dataset, image, model, {the model identifier returned by the API,} settings, seed, raw
response, parsed fields, latency and token use. Raw responses were kept unedited, and the prompt
texts are stored with their SHA-256 hashes.

\paragraph{Subset selection}
For the labelled datasets (PhotIQA, Davoudi et al., OADAT), objects were sorted by their mean human
label, divided into as many quantile bins as objects were needed to reach 50 images, and one object
was drawn per bin. The objects with the best- and worst-rated images were always included. The
label distribution of each subset matches its full dataset (two-sample Kolmogorov--Smirnov $D$ =
0.052, 0.053 and 0.062). For the unlabelled datasets (Digital Twin, Duke PAM, Meng et al.), objects
were drawn at random so that no source image, phantom or volunteer appeared twice before every
source had appeared once. The random seed was 0, and the subsets are stored as lists of image
identifiers. EFA, PHIRE and PAM3 have fewer than 50 images in total, so their subsets hold the whole dataset (8, 5 and 12 objects).

\paragraph{Subset validation}
On PhotIQA, the subset sampling did not meaningfully change how the image quality measures correlate with the human ratings (Table~\ref{tab:subset_validation_photiqa}).

\begin{table}[ht]
  \centering
  \caption{Validation of the PhotIQA study subset. Spearman correlation $\rho$ between each IQA
    measure (computed with \texttt{ipasc\_iqa}) and the human mean opinion score on the full
    dataset ($n = 1134$) and on the study subset ($n = 39$ rated images). For comparison,
    1{,}000 subsets were redrawn with the same sampling rule, and the table gives their median
    $\rho$, 95\,\% range, and the percentile of the study subset among them. FR, full reference.
    RR, reduced reference. NR, no reference. The ranking of the measures by $|\rho|$ is
    preserved (Kendall $\tau = 0.79$ between full set and subset, against a median of 0.82 and a
    95\,\% range of 0.67--0.92 for the redrawn subsets), and the mean absolute difference in $\rho$ is 0.06.}
  \label{tab:subset_validation_photiqa}
  \begin{tabular}{llrrrcr}
    \toprule
    & & \multicolumn{2}{c}{$\rho$} & \multicolumn{3}{c}{Redrawn subsets} \\
    \cmidrule(lr){3-4} \cmidrule(lr){5-7}
    Measure & Type & Full & Subset & Median & 95\,\% range & Pct. \\
    \midrule
    MS-SSIM  & FR & $0.91$  & $0.89$  & $0.92$  & $[0.86, 0.95]$   & 11 \\
    HaarPSI  & FR & $0.87$  & $0.86$  & $0.86$  & $[0.80, 0.91]$   & 49 \\
    LPIPS    & FR & $-0.84$ & $-0.85$ & $-0.85$ & $[-0.91, -0.76]$ & 59 \\
    FSIM     & FR & $0.84$  & $0.78$  & $0.78$  & $[0.70, 0.84]$   & 48 \\
    GMSD     & FR & $-0.83$ & $-0.83$ & $-0.85$ & $[-0.90, -0.78]$ & 70 \\
    PSNR     & FR & $0.79$  & $0.76$  & $0.82$  & $[0.73, 0.88]$   & 7  \\
    TV       & NR & $-0.79$ & $-0.79$ & $-0.82$ & $[-0.88, -0.72]$ & 77 \\
    DISTS    & FR & $-0.76$ & $-0.79$ & $-0.72$ & $[-0.82, -0.58]$ & 12 \\
    SSIM     & FR & $0.71$  & $0.68$  & $0.68$  & $[0.52, 0.78]$   & 52 \\
    VIF      & FR & $0.66$  & $0.57$  & $0.65$  & $[0.48, 0.76]$   & 18 \\
    SNR      & RR & $0.39$  & $0.62$  & $0.42$  & $[0.15, 0.65]$   & 96 \\
    CNR      & RR & $0.39$  & $0.62$  & $0.42$  & $[0.16, 0.65]$   & 96 \\
    CLIP-IQA & NR & $0.14$  & $0.06$  & $0.08$  & $[-0.13, 0.27]$  & 41 \\
    \bottomrule
  \end{tabular}
\end{table}

\end{document}